\documentclass[twoside,11pt]{article}
\usepackage[preprint]{jmlr2e}
\usepackage{bbm}
\usepackage{csquotes}
\usepackage{placeins}
\usepackage{booktabs}
\usepackage{algorithm}
\usepackage{algpseudocode}
\usepackage[dvipsnames, table]{xcolor}
\usepackage{mathtools}
\mathtoolsset{showonlyrefs}

\usepackage{pgfplots}
\pgfplotsset{compat=1.16}
\usepackage{tikz}
\usetikzlibrary{arrows.meta,positioning,calc,decorations.pathreplacing}
\usetikzlibrary{decorations.markings}

\newtheorem{assumption}[theorem]{Assumption}

\renewcommand{\d}{\mathrm{d}}
\newcommand{\dd}{\,\d}
\newcommand{\ev}{\mathbf{E}}
\newcommand{\e}{\mathrm{e}}

\newcommand{\re}{\texttt{RE} }

\newcommand{\ce}{\texttt{CE} }

\newcommand{\logvar}{\texttt{LogVar} }
\newcommand{\wlogvar}{\texttt{wLogVar} }
\newcommand{\logvara}{\texttt{LogVar(a)} }
\newcommand{\moment}{\texttt{Moment} }
\newcommand{\momenta}{\texttt{Moment(a)} }

\definecolor{crimson2143940}{RGB}{214,39,40}
\definecolor{darkgray176}{RGB}{176,176,176}
\definecolor{darkorange25512714}{RGB}{255,127,14}
\definecolor{forestgreen4416044}{RGB}{44,160,44}
\definecolor{lightgray204}{RGB}{204,204,204}
\definecolor{mediumpurple148103189}{RGB}{148,103,189}
\definecolor{sienna1408675}{RGB}{140,86,75}
\definecolor{steelblue31119180}{RGB}{31,119,180}

\jmlrheading{--}{2026}{1-49}{--/--}{--/--}{xx-yyy}{Karl Hammar, Moritz Schauer, Adam Andersson and Benjamin Svedung Wettervik}
\ShortHeadings{Low-Variance Importance Sampling for SDEs}{Hammar, Schauer, Andersson and Svedung Wettervik}

\begin{document}

\title{Low-Variance Importance Sampling for Discretely Observed Stochastic Differential Equations}

\author{\name Karl Hammar \email hamkarl@chalmers.se \\
\addr 
Department of Electrical Engineering\\
Chalmers University of Technology\\
SE--412 96 Gothenburg, Sweden\\
Saab AB, Solhusgatan 10, SE--412 76, Gothenburg, Sweden
\AND
\name Moritz Schauer \email smoritz@chalmers.se \\
\addr Department of Mathematical Sciences\\
Chalmers University of Technology and University of Gothenburg\\
SE--412 96 Gothenburg, Sweden
\AND
\name Adam Andersson \email adam.andersson@chalmers.se \\
\addr Department of Mathematical Sciences\\
Chalmers University of Technology and University of Gothenburg\\
SE--412 96 Gothenburg, Sweden\\
Saab AB, Solhusgatan 10, SE--412 76, Gothenburg, Sweden
\AND
\name Benjamin Svedung Wettervik \email benjamin.svedungwettervik@saabgroup.com \\
\addr Saab AB, Solhusgatan 10, SE--412 76, Gothenburg, Sweden
}

\editor{--}

\maketitle
\thispagestyle{empty}

\begin{abstract}%
    We study how to train neural approximators of Doob's $h$-transform as proposals for importance sampling in continuous-discrete state-space models (CD-SSMs). Several idealized variational training objectives that admit the posterior as an optimum exist in the literature for characterizing Doob's drift. However, it is less clear how their implementable versions perform in terms of proposal quality.
    We address this by organizing representative objectives within an exponential-arc family and benchmarking their performance. The comparison reveals distinct failure modes: proposal-side objectives risk missing distribution modes, while posterior-side objectives tend to give higher variance estimators. Motivated by this trade-off, we introduce the weighted log-variance objective, which penalizes log-weight variability under both proposal and posterior measures and arises naturally within the exponential-arc framework. It produces low-variance estimators across our benchmarks and shows improved mode coverage in the multimodal setting.
    For multiple observations, we compare training recursively over inter-observation intervals with training jointly over the full observation horizon. We find that recursive training accumulates approximation errors, leading to inferior performance.
    Finally, we demonstrate that the learned proposals and associated value functions form a tractable approximation of the optimally twisted particle filter, which can reduce bias and variance of log-likelihood estimators over long observation sequences.
\end{abstract}


\section{Introduction}

    Consider a continuous-discrete state-space model (CD-SSM), where a hidden state of interest evolves in time according to a stochastic differential equation (SDE) which is noisily observed at discrete times. Mathematically this model takes the form
    \begin{equation}\label{eqn:uncondmodel_1}
        \begin{aligned}
            \d X_t &= f(X_t)\dd t + \sigma\dd W_t, \quad X_0 = x_0,\quad t\in [0,T],\\
            Y_i\mid X_{t_i} &\sim G_i(\cdot\mid X_{t_i}), \quad 0<t_1< t_2< \dots < t_N = T,
        \end{aligned}
    \end{equation}
    with drift function $f$, diffusion matrix $\sigma$, initial state $x_0$ and observation kernels $G_i$. We are interested in importance sampling of the posterior path measure, and in particular, estimation of the observation likelihood. The efficiency of importance sampling is closely tied to the variance of the importance weights, with lower variance indicating more effective use of samples. 
    The optimal proposal, characterized by having zero weight variance, is the posterior law given by Bayes' rule, which is the law of a controlled SDE:
    \begin{align}\label{eqn:controlled_sde_1}
        \d X_t = \left[f(X_t)+ \sigma \sigma^\top\nabla_x \log \ell(t,x)\big|_{x=X_t}\right]\dd t + \sigma\dd W_t, \quad X_0 = x_0.
    \end{align}
    Here, $\ell(t,x)$ is the likelihood of all future observations given $X_t = x$. This is known as Doob's $h$-transform. It is a superposition of the old drift and a new drift term which moves the process in such a way as to make future observations more likely. Since Doob's drift term is typically intractable, practical importance sampling requires approximation. A flexible approach is to parameterize the intractable drift term with a neural network, giving rise to a neural proposal SDE.
    This is attractive because, under suitable regularity assumptions, neural networks can approximate Doob's $h$-transform arbitrarily well, presenting a path toward near zero-variance importance sampling in nonlinear models.

    Training a neural proposal SDE to approximate the posterior requires an objective function (loss) that has the posterior as its optimum. Stochastic optimal control (SOC) provides one such formulation, identifying the posterior as the law induced by the solution to an optimal control problem, see~\citet{tzen2019theoreticalguaranteessamplinginference, park2025amortizedcontrolcontinuousstate}. The associated cost functional can be minimized directly. More generally, connections to forward-backward SDEs and the Hamilton--Jacobi--Bellman equation give rise to a range of associated objectives~\citep{deepBSDEoriginal,andersson2023convergencerobustdeepfbsde, wang2026variationalsmoothinginferencesdes, domingoenrich2024taxonomylossfunctionsstochastic}. In~\citet{nusken2023solvinghighdimensionalhamiltonjacobibellmanpdes}, these perspectives are unified. The authors study several objectives based on divergences between proposal and posterior measures, introducing in particular the log-variance divergence. However, while these objectives share an ideal optimum at which the importance weights are constant, they can behave very differently away from that optimum. Moreover, implementable objectives require finite-sample approximation and numerical discretization, and optimization is performed within restricted variational families such as neural networks. Our focus here is to understand the characteristics of existing and new objectives, and how the resulting proposals perform in terms of importance-weight variance, estimator bias, effective sample size and mode coverage in the context of importance sampling in smoothing problems.

    A second question is how to apply these objectives in the multiple-observation case. Doob's $h$-transform tells us that the control needs to depend on observations strictly in the future, but there is ambiguity surrounding the training approach. Should one exploit the recursive structure of Doob's control and train interval-wise, using approximate value functions to decompose the problem into smaller optimization problems, or should one train on entire trajectories at once, retaining the full dependence between observations at the cost of a single, more complex optimization problem? Previous studies that consider multiple observations include~\citet{park2025amortizedcontrolcontinuousstate}, who use an ELBO derived from stochastic optimal control, and~\citet{wang2026variationalsmoothinginferencesdes}, who train using PDE residuals and observation-time jump conditions. The former is closer to our variational training setup, but does not compare full with recursive, interval-wise training. Its \enquote{simulation free} model class also leaves an irreducible variational gap when the posterior lies outside that model family.
    
    Finally, we consider the problem of inference in the long observation sequence regime, where approximation of the smoothing distribution over the full time horizon becomes increasingly challenging. Sequential Monte Carlo methods (particle filters) are particularly useful in this regime for estimating the observation likelihood. In this setting,~\citet{chopin2023computationaldoobshtransformsonline} use neural approximations of Doob's transform to learn locally optimal proposals, incorporating the next observation when proposing each trajectory segment. We extend this to the twisted particle filtering case, where an arbitrary lookahead (number of future observations to use) can be used. Since the quantities characterizing the optimal twisting construction are closely related to the same future-observation likelihoods appearing in Doob's transform, we show that learned multi-observation controls and value functions can be effectively reused within a twisted particle filter.

\subsection{Contribution}
    We consider direct approximation of Doob's drift term with neural networks for the multiple-observation case, with a particular focus on importance sampling. Our contributions are:
    \begin{itemize}
        \item We observe that several variational objectives for approximating Doob's control can be naturally organized along an exponential arc construction between the proposal and posterior measures, relating common objectives such as relative entropy, cross entropy, and log-variance.
        \item We benchmark several prevalent loss functions from the literature, complementing previous comparative analyses with importance sampling and smoothing metrics such as effective sample size and variance of log-likelihood estimators.
        \item  We find that the benchmarked losses are unsatisfactory with respect to either the variance of these estimators or mode collapse, and therefore propose a weighted log-variance loss that combines proposal- and posterior-side weight contraction, outperforming the other benchmarked loss functions.
        \item We compare recursive training based on Doob's multi-observation transform with joint training on full trajectories, finding that the smaller recursive optimization problems come at the cost of accumulating approximation errors and worse overall performance.
        \item We combine the learned components to obtain an approximation of the optimally twisted particle filter and show that variance and bias of log-likelihood estimators can be effectively reduced in the case of long observation sequences.
    \end{itemize}
\subsection{Outline}
    In Section~\ref{sec:importance_sampling_for_smoothing} we define the smoothing problem, describe Doob's $h$-transform for the case of multiple observations and formally connect it to importance sampling. In Section~\ref{sec:characterization_of_conditional_path_measure} we explain the exponential arc framework by which several popular loss functions can be derived as special cases. In Section~\ref{sec:loss_functions_and_training_approach} we make a selection of loss functions, contrasting idealized and implementable versions, that are suitable for training the neural proposal SDE. In Section~\ref{sec:training_paradigms} we describe the two alternative training approaches for multiple observations: full and recursive training. In Section~\ref{sec:experiments} we benchmark selected loss functions and training approaches for multiple observations. In Section~\ref{sec:twisting} we apply the trained methods to twisted particle filtering, and finally, in Section~\ref{sec:conclusion} we summarize our findings.

\subsection{Notations}
    We denote the continuous functions from a set $\mathsf D$ to a set $\mathsf T$ by $C(\mathsf D;\mathsf T)$. Let $\mathsf X:= C([0,T];\mathbb R^d)$ for $T>0$ and $d\in \mathbb N$ be equipped with the Borel $\sigma$-algebra $\mathcal X:=\mathcal B(\mathsf X)$. Let $t_i\in [0,T]$ be such that $0 = t_0< t_1<t_2<\dots< t_N = T$. We let $\mathsf X_i := C((t_{i-1},t_i];\mathbb R^d)$, equipped with the Borel $\sigma$-algebra $\mathcal X_i:=\mathcal B(\mathsf X_i)$, and denote the restriction of $x\in \mathsf X$ to $(t_{i-1},t_i]$ by $x_i$. Moreover, we denote its value at time $t_i$ by $x_i^+:= x_i(t_i)$ and, more generally, write $x_t = x(t)$. We use both $x_i\in\mathsf X_i$ and $x_{t_i}\in \mathbb R^d$, with the meaning clear from context.

\section{Importance Sampling for the Smoothing Problem}\label{sec:importance_sampling_for_smoothing}
    We set up the continuous-discrete state-space model in detail. Let $(\Omega, \mathcal F, (\mathcal F_t)_{t\in [0,T]}, \mathbb P)$ be a filtered probability space fulfilling the usual conditions with a $d'$-dimensional, $\mathcal F_t$-adapted standard Brownian motion $W = (W_t)_{t\in[0,T]}$. Consider on $t\in [0,T]$, for $T>0$, the stochastic differential equation
    \begin{align}\label{eqn:unconditional_sde}
        \d X_t = f(X_t)\dd t + \sigma\dd W_t,\quad X_0 = x_0\in \mathbb R^d,
    \end{align}
    describing the time evolution of a latent state $X_t$ with drift function $f:\mathbb R^d\rightarrow \mathbb R^d$ and diffusion matrix $\sigma\in \mathbb R^{d\times d'}$. We assume that the SDE admits a unique global strong solution $X := (X_t)_{t\in[0,T]}$ adapted to $(\mathcal F_t)_{t\in[0,T]}$ for every $x_0\in \mathbb R^d$, which it does under standard conditions. For example, a local Lipschitz assumption and a Khasminskii-type condition, see~\cite{mao2007stochastic}, are sufficient for our purposes.

    At times $0<t_1<\dots<t_N=T$ the latent diffusion is noisily observed. Let $(\mathsf Y_i,\mathcal Y_i)$ be a sequence of measurable observation spaces and set $(\mathsf Y,\mathcal Y):= (\prod_{i=1}^N\mathsf Y_i,\bigotimes_{i=1}^N\mathcal Y_i)$. Assume that the observations are generated by observation kernels $G_i(\d y_i\mid X_{t_i}(\omega))$ that are conditionally independent with respect to the latent diffusion. Moreover, assume that $G_i$ admits densities $g_i$ with respect to dominating measures $\eta_i$, i.e.,  $G_i(\d y_i\mid X_{t_i}(\omega)) = g_i(y_i\mid X_{t_i}(\omega))\eta_i(\d y_i)$. Set $g(y\mid X(\omega)) := \prod_{i=1}^N g_i(y_i\mid X_{t_i}(\omega))$, $\eta(\d y) := \prod_{i=1}^N \eta_i(\d y_i)$ and $G(\d y \mid X(\omega)) = g(y\mid X(\omega))\eta(\d y)$. Typically, $\eta_i$ is Lebesgue measure for continuous observations or counting measure for discrete observations. The diffusion and observation kernels define a joint measure on $(\Omega\times \mathsf Y,\mathcal F\otimes\mathcal Y)$ by
    \begin{align}
        \mathbb P^{X,Y}(\d \omega,\d y) = \mathbb P(\d \omega)G(\d y\mid \omega),
    \end{align}
    which describes the joint law of Brownian motions, the corresponding strong solutions $X$ and the observations. For inference, we are interested in conditioning $\mathbb P$ on an arbitrary observation. Thus, we seek the reverse factorization of the joint law as $\mathbb P^{X,Y}(\d\omega,\d y)=\mathbb P^{\star,y}(\d \omega)\mathbb P^Y(\d y)$, where $\mathbb P^{\star,y}$ is the smoothing kernel, and the marginal observation law $\mathbb P^Y$ is given as
    \begin{equation}\label{eqn:observation_marginal}
    \begin{aligned}
        \mathbb P^Y(\d y) &= L(y)\eta(\d y),\\
        L(y) &= \ev_{\mathbb P}[g(y\mid X)],
    \end{aligned}
    \end{equation}
    where $\ev_{\mathbb P}$ denotes expectation under $\mathbb P$ and $L(y)$ is the marginal likelihood. For each $i$ and each $y_i\in\mathsf Y_i$, we assume that $x\mapsto g_i(y_i\mid x)$ is strictly positive and bounded, implying $0<L(y)<\infty$ for every $y\in\mathsf Y$. For a fixed $y\in \mathsf Y$ the corresponding smoothing distribution is then
    \begin{align}\label{eqn:posterior_kernel}
        \mathbb P^{\star,y}(\d \omega) &= \frac{1}{L(y)}\mathbb P(\d \omega) g(y\mid X(\omega)),
    \end{align}
    which is a central object in this work. Observe that our assumptions on $g_i$ and $L(y)$ imply absolute continuity both ways, i.e., $\mathbb P\ll\mathbb P^{\star,y}$ and $\mathbb P^{\star,y}\ll\mathbb P$, and hence the laws are equivalent for every~$y$, denoted $\mathbb P\sim\mathbb P^{\star,y}$.

\subsection{Doob's \texorpdfstring{$h$}{h}-transform}
    The characterization of the posterior measure via a global likelihood factor in~\eqref{eqn:posterior_kernel} can be translated to a local characterization with an SDE that describes the conditioned dynamics. This is known as Doob's $h$-transform. It is typically presented in the case of a single terminal time observation but as shown in~\cite{moritz_composition}, it can be extended to any Markov model with a compositional structure such as computational graphs. Let $X_s^{t,x}$ denote the solution started from $x$ at time $t$. For our problem, define for $i=1,\dots, N$
    \begin{align}
        h_i^y(t,x) := \ev_{\mathbb P}\left[\prod_{j=i}^Ng_j(y_j\mid X_{t_j}^{t,x})\right], \quad t\in[t_{i-1},t_i],\quad x\in\mathbb R^d.
    \end{align}
    These interval-wise $h$-functions describe the likelihood of future observations starting from each state $x$; when finite, they provide a version of the corresponding conditional expectation given $X_t$. We make the following assumption, which in particular requires them to be finite everywhere:
    \begin{assumption}[Regularity of the Doob Functions]\label{ass:doob-regularity}
        For each fixed $y\in\mathsf Y$ and $i=1,\dots,N$,
        \begin{align}
            h_i^y
            \in
            C([t_{i-1},t_i]\times\mathbb R^d)
            \cap
            C^{1,2}((t_{i-1},t_i)\times\mathbb R^d).
        \end{align}
    \end{assumption}
    In Appendix~\ref{sec:doob_regularity_conditions}, we provide a set of conditions on $f,\sigma$ and $g_i$ that is well suited to our setting and ensures that Assumption~\ref{ass:doob-regularity} holds. However, establishing weak conditions under which this holds formally is not the focus of this work. The $h$-functions satisfy matching/recursion relations, as shown by the next lemma.
    \begin{lemma}[Doob Recursion]\label{lem:recursion_lemma}
        For every $i\in 1,\dots, N$ and $y\in \mathsf Y$ we have the recursive relationship
        \begin{align}\label{eqn:h_local_ev}
        h_i^y(t,x) = \ev_{\mathbb P}[g_i(y_i\mid X_{t_i}^{t,x})h_{i+1}^y(t_i,X_{t_i}^{t,x})], \quad x\in\mathbb R^d,t\in[t_{i-1},t_i],
        \end{align}
        with $h_{N+1} \equiv 1$ and the special case at observation times
        \begin{align}
            h_i^y(t_i,x) = g_i(y_i\mid x)h_{i+1}^y(t_i,x).
        \end{align}
    \end{lemma}
    The proof is supplied in Appendix~\ref{sec:recursion_lemma_proof}. Lemma~\ref{lem:recursion_lemma} has a useful interpretation: it shows that $h_i^y$ is determined by the observation at time $t_i$ via $g_i$, and the information about all future observations, as summarized by $h_{i+1}^y(t_i,x)$. The $h$-functions thus act like information carriers, accumulating information backward in time, with the implication that all $h_i$ can be obtained recursively. Finally, we formulate Doob's $h$-transform for the multiple observation case: 
    \begin{proposition}[Multiple-observation Doob's $h$-transform]
    \label{thm:doob}
    Let $y\in\mathsf Y$ be fixed and suppose
    Assumption~\ref{ass:doob-regularity} holds. For $i=1,\ldots,N$, define
    \begin{align}
    u_i^{\star,y}(t,x)
    :=
    \sigma^\top\nabla_x\log h_i^y(t,x),
    \qquad
    t\in(t_{i-1},t_i),
    \end{align}
    and concatenate these controls as
    \begin{align}
    u^{\star,y}(t,x)
    :=
    \sum_{i=1}^N
    u_i^{\star,y}(t,x)
    \mathbbm{1}_{(t_{i-1},t_i)}(t).
    \end{align}
    Here, $\mathbbm{1}_{A}$ denotes the indicator function of a set $A$.
    Then, under the smoothing measure $\mathbb P^{\star,y}$,
    \begin{align}
    W_t^{\star,y}
    :=
    W_t
    -
    \int_0^t
    u^{\star,y}(s,X_s)\dd s
    \end{align}
    is a Brownian motion. Consequently, under $\mathbb P^{\star,y}$ the latent
    process satisfies
    \begin{align}
    \dd X_t
    =
    \left(
    f(X_t)
    +
    \sigma u^{\star,y}(t,X_t)
    \right)\dd t
    +
    \sigma\dd W_t^{\star,y},\quad X_0 = x_0.
    \end{align}
    \end{proposition}
    The proof is supplied in Appendix~\ref{sec:doob_proof}. A related formulation of the multiple-observation Doob's $h$-transform is given by~\citet{park2025amortizedcontrolcontinuousstate}. Doob's $h$-transform gives useful structure for the conditioned process. In particular, it is a Markov process and the optimal control only depends on future observations. Moreover, the optimal drift term admits a nice interpretation: it pulls the process in the direction of making future observations more likely.

\subsection{Importance Sampling}

    Sampling from the posterior SDE implied by Doob's $h$-transform is typically not possible due to the intractability of $u^{\star,y}$. However, the form~\eqref{eqn:posterior_kernel} suggests a simple alternative: generate samples from the prior and weight them by the likelihood factor. Moreover, $L(y)$ can be estimated directly from the same samples using~\eqref{eqn:observation_marginal}. This is known as the bootstrap sampler. Unfortunately, it is often inefficient because the weights can have high variance, requiring a large number of samples to achieve the desired accuracy. A popular approach to overcome these issues is importance sampling, of which bootstrap sampling is a special case.
    \begin{proposition}[Self-normalized Importance Sampling]\label{prop:importance_sampling}
        Consider a fixed observation sequence $y\in \mathsf Y$. Let $\mathbb P^{u,y}$ be a proposal measure with $\mathbb P^{u,y}\sim \mathbb P$, so that the Radon--Nikodym derivative $\frac{\d \mathbb P}{\d \mathbb P^{u,y}}$ is defined. Assume that $\{\omega^m\}_{m=1,\dots,M}$ are independent samples from $\mathbb P^{u,y}$. Define unnormalized importance weights $\tilde w^m := g(y\mid X(\omega^m))\frac{\d \mathbb P}{\d \mathbb P^{u,y}}(\omega^m)$, correcting for mismatch between the proposal and target. Finally, let $w^m = \tilde w^m/\sum_{\ell=1}^M\tilde w^\ell$ be the self-normalized versions of those weights. It holds that:
        \begin{enumerate}
            \item \textbf{Unbiased estimator:} The unnormalized weights are individually unbiased estimates of the observation likelihood, i.e., for all $m$
            \begin{align}
                \ev_{\mathbb P^{u,y}}\left[\tilde w^m\right] = L(y).
            \end{align}
            Moreover, if $\mathbb P^{u,y}=\mathbb P^{\star,y}$, then $\tilde w^m=L(y)$ almost surely and hence has zero variance.
            \item \textbf{Weak convergence:} For every continuous bounded test function $\varphi\in C_{\mathrm{b}}(\mathsf X)$,
            \begin{align}
                \sum_{m=1}^M
                \varphi(X(\omega^m))w^m \rightarrow \ev_{\mathbb P^{\star,y}}[\varphi(X)]\quad \text{a.s. when }M\rightarrow\infty.
            \end{align}
        \end{enumerate}
    \end{proposition}
    The proof is provided in Appendix~\ref{sec:proof_importance_sampling}. Effective importance sampling thus requires a proposal measure $\mathbb P^{u,y}$ that is close to the posterior $\mathbb P^{\star,y}$. Taking into account that we require $\mathbb P\sim \mathbb P^{u,y}$, a convenient class of proposal processes are those that differ only in their drift and whose Radon--Nikodym derivatives are given by Girsanov's theorem. For this purpose, let $\mathbb P^{u,y}$ be induced by an exponential change of measure
    \begin{align}
        \frac{\d \mathbb P^{u,y}}{\d \mathbb P}
        = Z_T^{u,y},\quad Z_t^{u,y}
        =
        \exp\left(
        \int_0^t u^y(s,X_s)^\top \dd W_s
        -\frac12\int_0^t \|u^y(s,X_s)\|^2 \dd s
        \right),
    \end{align}
    with $u^y\in \mathcal U$ where $\mathcal U$ is the class of admissible control functions
    \begin{align}
    \mathcal U
        :=
        \left\{
        u^y:[0,T]\times\mathbb R^d\to\mathbb R^{d'}
        \,\middle|\,
        \begin{array}{l}
            \displaystyle
            \int_0^T \|u^y(t,X_t)\|^2\dd t<\infty,
            \quad \mathbb P\text{-a.s.},\\[2mm]
            \displaystyle
            (Z_t^{u,y})_{t\in[0,T]}
            \text{ is a true martingale}
        \end{array}
        \right\}.
    \end{align}
    In particular, Novikov's condition is sufficient to ensure membership in $\mathcal{U}$. Since $Z_T^{u,y}>0$ holds $\mathbb P$-a.s. for every $u^y\in\mathcal U$, the induced proposal measure is in fact equivalent to the prior $\mathbb P^{u,y}\sim\mathbb P$ and consequently $\mathbb P^{u,y}\sim\mathbb P^{\star,y}$.

    Every $u^y\in \mathcal U$ induces a \textit{controlled} SDE suitable for importance sampling:
    \begin{align}\label{eqn:controlled_sde}
        \d X_t = \left[f(X_t)+ \sigma u^y(t,X_t)\right]\dd t + \sigma\dd W_t^{u,y},\quad X_0 = x_0,\quad t\in [0,T],
    \end{align}
    where, by Girsanov's theorem, $W_t^{u,y}$ is a $\mathbb P^{u,y}$-Brownian motion. The importance weight for this family of proposal measures is given by
    \begin{align}\label{eqn:is_weight}
        \tilde w(\omega) = \exp\left(-\int_{0}^{T} u^y(s,X_s)^\top \dd W_s^{u,y}
    -\frac12 \int_{0}^{T} \|u^y(s,X_s)\|^2 \dd s\right)(\omega)
    g(y\mid X(\omega)).
    \end{align}
    A natural way to compare different $u^y\in \mathcal U$ is the variance of the importance weights. The optimal proposal in terms of giving constant weights is given by the posterior measure $\mathbb P^{\star,y}$ as induced by the corresponding drift $u^{\star,y}$. It is thus reassuring to know that $u^{\star,y}\in\mathcal U$:
    \begin{corollary}[Admissibility of Doob Control]
    \label{cor:doob-admissibility}
        Assume the conditions of Proposition~\ref{thm:doob} hold. Then
        $u^{\star,y}\in\mathcal U$.
    \end{corollary}
    The result follows almost directly from the proof of Proposition~\ref{thm:doob}, see Appendix~\ref{sec:doob-admissibility_proof}. As a concluding remark, we wish to emphasize that the posterior, the minimizer of weight variance and Doob's $h$-transform are all different characterizations of the same object. Finally, the fact that $u^{\star,y}\in\mathcal U$ naturally motivates variational formulations of the posterior over the family $\mathcal U$.

\section{Variational Formulations of the Posterior}\label{sec:characterization_of_conditional_path_measure}

     Aiming to later approximate the optimal control as characterized by Doob's $h$-transform with variational inference, we seek variational objectives whose optima coincide with Doob's solution. For this purpose, fix $y\in\mathsf Y$ and consider the logarithm of the Radon--Nikodym derivative between the posterior $\mathbb P^{\star,y}$ and a proposal $\mathbb P^{u,y}$ induced by $u^y\in \mathcal U$:
    \begin{align}
        \ell_{u,y}:=\log\frac{\d \mathbb P^{\star,y}}{\d \mathbb P^{u,y}}.
    \end{align}
    For notational clarity, throughout this section only, we suppress the dependence on the fixed observation $y$, writing $\mathbb P^u:=\mathbb P^{u,y}$, $\mathbb P^\star:=\mathbb P^{\star,y}$, $\ell_{u}:=\ell_{u,y}$ and $u^{\star,y} = u^\star$. Note that $\ell_u$ is equal to the log importance weight up to the unknown additive constant $\log L(y)$. Naturally, it is a random variable and for the optimal control $u^\star$ it is constant. The classical variational formulation for the posterior is the Donsker--Varadhan variational formulation:
    \begin{align}
        \log L(y) &= \sup_{\mathbb Q\ll\mathbb P} \bigg\{\ev_{\mathbb Q}\bigg[\log \prod_{i=1}^N g_i(y_i\mid X_{t_i})\bigg] - \operatorname{KL}(\mathbb Q\,\|\, \mathbb P)\bigg\}.
    \end{align}
    It states that the posterior is a trade-off between high likelihood and being close to the prior in terms of Kullback--Leibler divergence. The Donsker–Varadhan variational formulation is particularly useful due to its connections to stochastic optimal control and dynamic programming. For our purposes this formulation is a nice baseline, but it is not the only~one.

    In order to broaden the perspective, consider the exponential arc
    $(\mathbb P_\lambda^u)_{\lambda\in[0,1]}$, which interpolates between the equivalent probability measures $\mathbb P^u$ and
    $\mathbb P^\star$. It is defined by
    \[
        \frac{\d \mathbb P_\lambda^u}{\d \mathbb P^u}
        =
        \exp\{\lambda\ell_u - K_u(\lambda)\},
        \qquad
        K_u(\lambda)
        =
        \log \ev_{\mathbb P^u}\!\left[\exp(\lambda\ell_u)\right].
    \]
    By construction the endpoints are $\mathbb P_0^u=\mathbb P^u$ and
    $\mathbb P_1^u=\mathbb P^\star$. In words, $\mathbb P_\lambda^u$ is obtained by affine interpolation in
    log-density space, followed by normalization. The logarithmic integration constant $K_u$ is a nonpositive convex profile on $[0,1]$ that provides a notion of separation between the two endpoints. The shape of the curve $K_u$ encodes different divergences and possible variational objectives. 
    Connections between exponential interpolation and various divergences have been established in the literature; see, e.g.,~\citet{nielsen_exp_interpolation}. Here, we apply this perspective to the proposal--posterior pair yielding the following characterization.
    \begin{proposition}[Characterization of the Profile $K_u$]\label{prop:profile_characterization}
        The profile $K_u$ is finite, convex and nonpositive on $[0,1]$, with $K_u(0)=K_u(1)=0$.
        Moreover, $K_u$ is strictly convex on $[0,1]$ if and only if
        $\mathbb P^u \neq \mathbb P^\star$; otherwise $K_u\equiv 0$.
        If, in addition, there exists $\varepsilon>0$ such that
        $K_u(\lambda)<\infty$ for all $\lambda\in(-\varepsilon,1+\varepsilon)$,
        then, for all $\lambda\in[0,1]$,
        \begin{align}
            K_u'(\lambda)
            &=
            \ev_{\mathbb P_\lambda^u}[\ell_u],\qquad
            K_u''(\lambda)
            =
            \operatorname{Var}_{\mathbb P_\lambda^u}(\ell_u).
        \end{align}
    \end{proposition}
    The proof is given in Appendix~\ref{sec:profile_characterization_proof}.

\begin{figure}[H]
    \centering
\begin{tikzpicture}[
    x=1.25cm,y=0.9cm,
    line/.style={thick},
    dottedline/.style={thick,densely dotted},
    connector/.style={black},
    dot/.style={circle,fill,inner sep=1.4pt},
    opendot/.style={circle,draw,thick,inner sep=4pt},
    lab/.style={},
    method/.style={
        font=\scriptsize,
        draw=black!45,
        rounded corners=1pt,
        fill=white,
        fill opacity=0.82,
        text opacity=1,
        inner sep=2pt,
        align=center
    },
]
    \def\tstep{3}
    \def\rowsep{1.4}
    \def\xzero{0}
    \pgfmathsetmacro{\xone}{\tstep}
    \pgfmathsetmacro{\xtwo}{2*\tstep}
    \def\xleft{-0.6}
    \def\xlabel{-1.35}
    \def\xlabelaxis{-1.1}
    \pgfmathsetmacro{\xright}{\xtwo+0.7}
    \pgfmathsetmacro{\xshort}{\xone+0.7}
    \def\ytop{3.5}
    \pgfmathsetmacro{\yK}{\ytop-\rowsep}
    \pgfmathsetmacro{\yKp}{\ytop-2*\rowsep}
    \pgfmathsetmacro{\yKpp}{\ytop-3*\rowsep}

    \draw[dottedline] (\xleft,\ytop) -- (\xzero,\ytop);
    \draw[line] (\xzero,\ytop) -- (\xtwo,\ytop);
    \draw[dottedline] (\xtwo,\ytop) -- (\xright,\ytop);

    \foreach \x/\txt in {\xzero/{\lambda=0},\xone/{\lambda=1},\xtwo/{\lambda=2}} {
        \draw[line] (\x,\ytop-0.15) -- (\x,\ytop+0.15);
        \node[lab,above] at (\x,\ytop+0.25) {$\txt$};
    }

    \draw[line,color=gray,opacity=0.5] (\xzero,\yKpp) -- (\xzero,\ytop);
    \draw[line,color=gray,opacity=0.5] (\xone,\yKpp) -- (\xone,\ytop);
    \draw[line,color=gray,opacity=0.5] (\xtwo,\yK) -- (\xtwo,\ytop);

    \node[lab,anchor=east] at (\xlabel,\yK) {$K_u(\lambda)$};
    \draw[dottedline] (\xlabelaxis,\yK) -- (\xzero,\yK);
    \draw[line] (\xzero,\yK) -- (\xtwo,\yK);
    \draw[dottedline] (\xtwo,\yK) -- (\xright,\yK);

    \node[dot] at (0.5*\tstep,\yK) {};
    \draw[connector] (0.5*\tstep,\yK) -- (1,\yK+0.13);
    \node[method,above] at (\xzero,\yK+0.13)
        {(log) Hellinger affinity\\$K_u(\frac12)= \log A(\mathbb P^\star, \mathbb P^u)$};

    \node[dot] at (\xtwo,\yK) {};
    \node[method,above] at (\xtwo,\yK+0.15)
        {Variance\\$K_u(2)=R_2(\mathbb P^\star\Vert\mathbb P^u)$\\
        $=\log\bigl(1+\chi^2(\mathbb P^\star\Vert\mathbb P^u)\bigr)$};

    \draw[->] (\xone+0.25,\yK+0.43) .. controls (\xone-0.05,\yK+0.25) and (\xone-0.55,\yK+0.25) .. (\xone-0.6,\yK);
    \draw[->] (\xone+0.25,\yK+0.43) .. controls (\xone+0.25,\yK+0.25) and (\xone-0.10,\yK+0.25) .. (\xone-0.1,\yK);
    \draw[->] (\xone+0.25,\yK+0.43) .. controls (\xone+0.55,\yK+0.25) and (\xone+0.90,\yK+0.25) .. (\xone+0.9,\yK);
    \node[method,anchor=south] at (\xone,\yK+0.43)
        {Rényi continuum $(\lambda>0,\lambda\neq 1)$\\$K_u(\lambda)
            =(\lambda-1)R_\lambda(\mathbb P^\star\Vert\mathbb P^u)$};

    \node[lab,anchor=east] at (\xlabel,\yKp) {$K'_u(\lambda)$};
    \draw[dottedline] (\xlabelaxis,\yKp) -- (\xzero,\yKp);
    \draw[dottedline] (\xzero,\yKp) -- (\xone,\yKp);
    \draw[dottedline] (\xone,\yKp) -- (\xshort,\yKp);

    \node[dot] at (\xzero,\yKp) {};
    \node[method,above] at (\xzero,\yKp+0.15)
        {(neg) Relative entropy\\$K_u'(0)=-\operatorname{KL}(\mathbb P^u\Vert \mathbb P^\star)$};

    \node[dot] at (\xone,\yKp) {};
    \node[method,above] at (\xone,\yKp+0.15)
        {Cross entropy\\$K_u'(1)=\operatorname{KL}(\mathbb P^\star\Vert \mathbb P^u)$};

    \node[lab,anchor=east] at (\xlabel,\yKpp) {$K''_u(\lambda)$};
    \draw[dottedline] (\xlabelaxis,\yKpp) -- (\xzero,\yKpp);
    \draw[line] (\xzero,\yKpp) -- (\xone,\yKpp);
    \draw[dottedline] (\xone,\yKpp) -- (\xshort,\yKpp);

    \draw[->] (\xone-\tstep/2,\yKpp+0.43) .. controls (\xone-0.30-\tstep/2,\yKpp+0.25) and (\xone-0.80-\tstep/2,\yKpp+0.25) .. (\xone-0.85-\tstep/2,\yKpp);
    \draw[->] (\xone-\tstep/2,\yKpp+0.43) .. controls (\xone-\tstep/2,\yKpp+0.25) and (\xone-0.35-\tstep/2,\yKpp+0.25) .. (\xone-0.35-\tstep/2,\yKpp);
    \draw[->] (\xone-\tstep/2,\yKpp+0.43) .. controls (\xone+0.30-\tstep/2,\yKpp+0.25) and (\xone+0.65-\tstep/2,\yKpp+0.25) .. (\xone+0.65-\tstep/2,\yKpp);
    \node[method,above] at (\xzero / 2 + \xone / 2,\yKpp+0.43)
        {($\lambda\in[0,1]$) Log-variance\\$K_u''(\lambda)=\operatorname{Var}_{\mathbb P_\lambda^u}(\ell_u)$};

    \node[method,anchor=west] at (\xone+1.2,\yKpp+0.50)
        {Jeffreys divergence\\$K_u'(1)-K_u'(0)
            =\displaystyle\int_0^1 K_u''(\lambda)\dd\lambda$\\
        $=\operatorname{KL}(\mathbb P^u\Vert\mathbb P^\star)
            +\operatorname{KL}(\mathbb P^\star\Vert\mathbb P^u)$};

\end{tikzpicture}
    \caption{Family of loss functions generated by $K_u(\lambda)$. Here, $R_\lambda$ denotes the R\'enyi divergence of order $\lambda$ and $A$ denotes the Hellinger affinity.}
    \label{fig:loss_function_framework}
\end{figure}
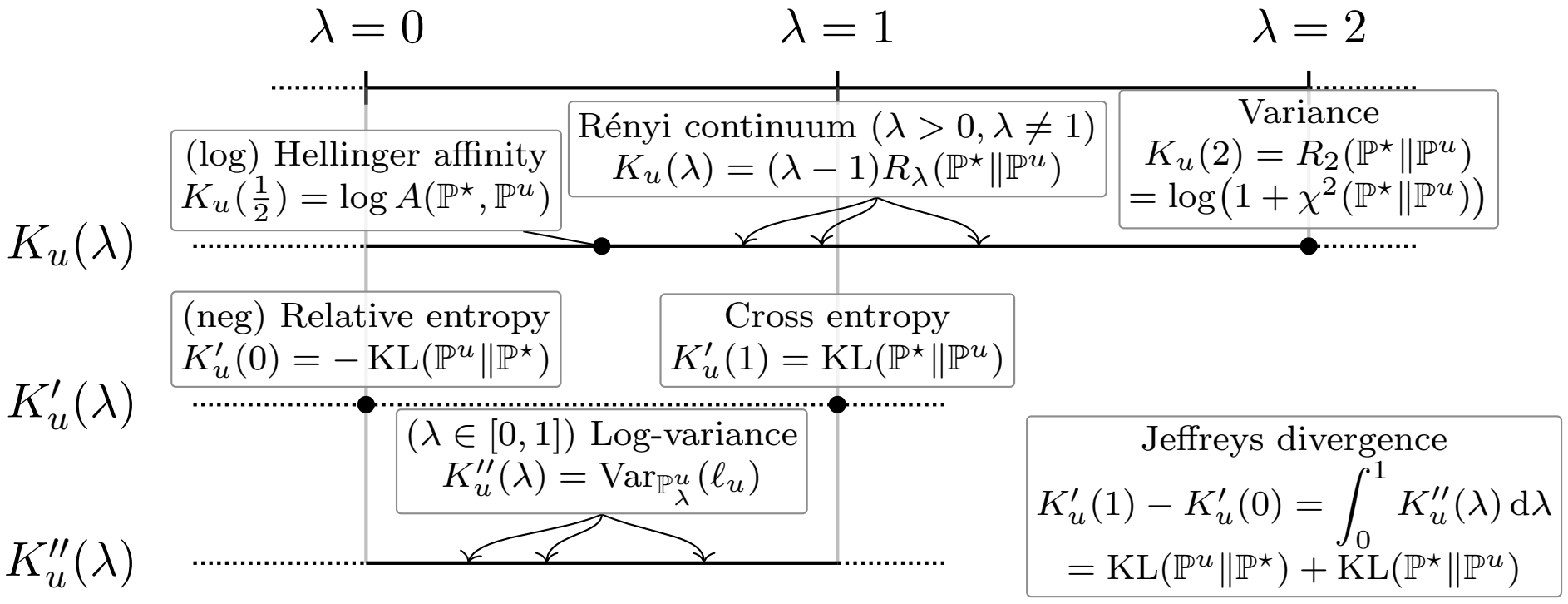

    \begin{corollary}[Equivalent Posterior Characterization]\label{corr:profile_characterization}
        Let the assumptions of Proposition~\ref{prop:profile_characterization} be fulfilled. Then each of the following conditions is equivalent to
        $\mathbb{P}^u=\mathbb{P}^\star$:
        \begin{align}
            K_u(\lambda) &= 0
            \text{ for some } \lambda\in(0,1),\\
            K_u'(\lambda) &= 0
            \text{ for some } \lambda\in\{0,1\},\\
            K_u''(\lambda) &= 0
            \text{ for some } \lambda\in[0,1].
        \end{align}
    \end{corollary}
    The proof is given in Appendix~\ref{sec:profile_characterization_corr_proof}.
    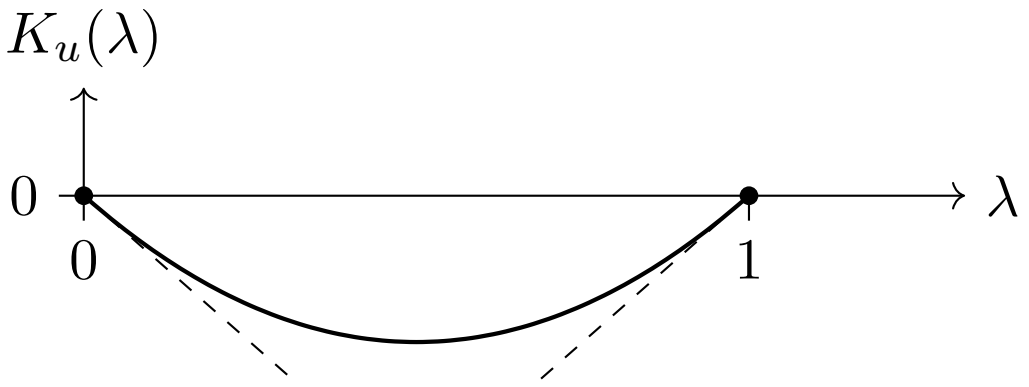
\begin{figure}[t]
    \centering
    \begin{tikzpicture}[scale=1.1]
        \draw[->] (0,0) -- (5.3,0) node[right] {$\lambda$};
        \draw[->] (0,0) -- (0,0.65) node[above] {$K_u(\lambda)$};

        \draw (0,0) -- (-0.15,0) node[left] {$0$};
        \draw (0,0) -- (0,-0.15) node[below] {$0$};
        \draw (4,0) -- (4,-0.15) node[below] {$1$};

        \draw[thick,domain=0:4,smooth,variable=\x]
            plot ({\x},{0.22*\x*(\x-4)});

        \fill (0,0) circle (1.6pt);
        \fill (4,0) circle (1.6pt);

        \draw[dashed] (0,0) -- (1.25,-1.10);

        \draw[dashed] (2.75,-1.10) -- (4,0);

    \end{tikzpicture}
    \caption{The log-weight free-energy profile between the proposal endpoint
    $\lambda=0$ and the posterior endpoint $\lambda=1$. 
    The curve is convex.
    }\label{fig:cgf_curve}
    \end{figure}
    The characteristic shape of the curve $K_u(\lambda)$ is shown in Figure~\ref{fig:cgf_curve}. From this characterization we get a family of objectives that may be suitable as loss functions. In fact, we can identify several known objectives from this framework:
    \begin{itemize}
        \item For $\lambda > 0$, $\lambda \neq 1$, $K_u(\lambda)$ is a $(\lambda-1)$-scaled R\'enyi divergence. In particular, for $\lambda = 1/2$, $K_u(1/2)$ is the logarithm of the Hellinger affinity,
        \[
            \exp K_u(1/2)
            =
            \int \sqrt{\frac{\d \mathbb P^\star}{\d \mathbb P^u}}\dd \mathbb P^u
            =
            \text{`` $\int \sqrt{\d \mathbb P^u\dd \mathbb P^\star}$ ''}.
        \]
        Extending the domain for extrapolation (assuming $\ev_{\mathbb P^u}[\exp(2\ell_u)]<\infty$) gives for $\lambda = 2$ the special case
        \begin{align}
            K_u(2)
            =
            \log\left(1+\chi^2(\mathbb P^\star\|\mathbb P^u)\right),
        \end{align}
        where $\chi^2(\mathbb P^\star\|\mathbb P^u)$ corresponds to the variance loss examined in~\citet{nusken2023solvinghighdimensionalhamiltonjacobibellmanpdes}. This continuous family of R\'enyi-based variational objectives, indexed by $\lambda$, is studied in~\citet{li2016renyidivergencevariationalinference} as a generalization of standard variational inference.

        \item The endpoint derivatives recover the two directed relative entropies,
        \begin{align}
            K_u'(0)
            &=
            -\mathrm{KL}(\mathbb P^u\,\|\,\mathbb P^\star),
            \qquad
            K_u'(1)
            =
            \mathrm{KL}(\mathbb P^\star\,\|\,\mathbb P^u).
        \end{align}

        \item The endpoint curvatures give the proposal- and posterior-side log-variances,
        \begin{align}
            K_u''(0)
            &=
            \operatorname{Var}_{\mathbb P^u}(\ell_u),
            \qquad
            K_u''(1)
            =
            \operatorname{Var}_{\mathbb P^\star}(\ell_u).
        \end{align}
        \item Integrating the curvature over the exponential arc gives the Jeffreys divergence,
        \begin{align}
            \int_0^1 K_u''(\lambda)\dd\lambda
            =
            K_u'(1)-K_u'(0)
            =
            \mathrm{KL}(\mathbb P^\star\,\|\,\mathbb P^u)
            +
            \mathrm{KL}(\mathbb P^u\,\|\,\mathbb P^\star).
        \end{align}
    \end{itemize}
    These relations are summarized in Figure~\ref{fig:loss_function_framework}.
    \begin{remark}
        Observe that while $K_u(\lambda)$ and $K_u''(\lambda)$ define continua of objectives that may be suitable as loss functions, $K_u'(\lambda) = 0$ does \emph{not} typically characterize the posterior.
    \end{remark}
    The second derivative $K_u''(\lambda) = \operatorname{Var}_{\mathbb P_\lambda^u}(\ell_u)$ is a type of ``Fisher information'' for the arc $(\mathbb P_\lambda^u)_{\lambda\in[0,1]}$ when it is viewed as an exponential family and corresponds to a subset of the family of log-variance divergences introduced in~\citet{nusken2023solvinghighdimensionalhamiltonjacobibellmanpdes}. Large values of $K_u''(\lambda)$ indicate regions of poor local
    overlap between probability distributions along the arc. 
    As an example, the (local) Hellinger affinity between $\mathbb P_\lambda^u$ and $\mathbb P_{\lambda+\epsilon}^u$ is approximately $\exp(-\epsilon^2 K_u''(\lambda)/8)$.
    
    \noindent The exponential-arc construction thus provides a common framework that includes a broad class of variational objectives that admit the posterior as their optima.

\section{Approximation of the Optimal Control}\label{sec:loss_functions_and_training_approach}
\newcommand{\equalconst}{\stackrel{+}{=}}

    We now turn to the practical use of variational objectives for training proposal laws. We select a set of loss functions based on their simplicity, prevalence in the literature and connection to the exponential arc framework. We distinguish between their idealized forms and their practical approximations, where expectations are estimated from samples and the underlying SDEs and integrals are discretized in time. In addition, we restrict the variational class to neural SDEs, parameterizing the control as $u=u^\theta$ with a fixed neural-network architecture and trainable parameters $\theta$. This restriction modifies the optimization landscape, potentially introducing new local minima, while the posterior control need not be attainable within the chosen variational family.
    
\subsection{Selection of Idealized Loss Functions}

    Guided by the exponential-arc characterization in Section~\ref{sec:characterization_of_conditional_path_measure}, we focus on losses associated with the proposal- and posterior-side first and second derivatives of $K_u(\lambda)$. We assume throughout that the moments appearing in the loss functions are finite. Regarding losses arising from first derivatives, we consider both the \textit{relative entropy} loss and the \textit{cross entropy} loss, corresponding to the proposal and posterior side derivatives of $K_u(\lambda)$. Using the outer expectation over $\mathbb P^Y$ to amortize over observations, these losses are defined by
    \begin{align}
        \mathcal L^{\re}(u)
        &:=
        \ev_{\mathbb P^Y}\Big[\operatorname{KL}\big(\mathbb P^{u,Y}\,\|\,\mathbb P^{\star,Y}\big)\Big] \equalconst \ev_{\mathbb P^Y}\big[\ev_{\mathbb P^{u,Y}}[V_{u,Y}]\big],\\
        \mathcal L^{\ce}(u)
        &:=
        \ev_{\mathbb P^Y}\Big[\operatorname{KL}\big(\mathbb P^{\star,Y}\,\|\,\mathbb P^{u,Y}\big)\Big]\equalconst \ev_{\mathbb P^Y}\big[\ev_{\mathbb P^{\star,Y}}[-V_{u,Y}]\big],\\
        V_{u,y}(\omega) &:= -\log \tilde w(\omega) =-(\ell_{u,y} + \log L(y)),
    \end{align}
    where $\equalconst$ denotes equality up to an additive constant that does not depend on trainable parameters and $V_{u,y}(\omega)$ is the negative log unnormalized importance weight, which importantly does not require $L(y)$ to be known. Regarding losses arising from the second derivatives, we consider the log-variance family
    \begin{align}
        \mathcal L_v^{\logvar}(u)
        &:=
        \ev_{\mathbb P^Y}\big[
        \operatorname{Var}_{\mathbb P^{v,Y}}
        (V_{u,Y})
        \big],
    \end{align}
    where $v^y\in\mathcal U$ and $\mathbb P^{v,Y}$ denotes the corresponding proposal kernel evaluated at the random observation $Y$. The choices $\mathbb P^{v,y}=\mathbb P^{u,y}$ and
    $\mathbb P^{v,y}=\mathbb P^{\star,y}$ correspond to the proposal- and posterior-side
    endpoint curvatures $K_u''(0)$ and $K_u''(1)$, respectively.

    We also consider an additional objective known as the moment loss because of its close relation to the log-variance loss and its use in previous work on sequential filtering. It is defined as
    \begin{align}
        \mathcal L_v^\moment(u)
        &:=
        \ev_{\mathbb P^Y}\left[
        \ev_{\mathbb P^{v,Y}}
        \left[
        \left(V_{u,Y}-\Lambda_{Y}\right)^2
        \right]\right],
    \end{align}
    where $\Lambda_{Y}$ is a learned approximation of $\ev_{\mathbb P^{v,Y}}[V_{u,Y}]$. During training, the parameters of $\Lambda_{Y}$ and $u^{y,\theta}$ are optimized jointly. This is also a family of losses indexed by $v^y\in \mathcal U$.
    \begin{remark}
        The case $v^y=0$ coincides with the so-called deep BSDE loss. The case $v^y\neq0$ is an evolution of the corresponding deep BSDE method and the version presented here additionally allows for different $v$. Note that if $\Lambda_{Y} = \ev_{\mathbb P^{v,Y}}[V_{u,Y}]$ (perfect network approximation) this loss reduces to $\mathcal L_v^\logvar(u)$.
        From the perspective of the log-variance divergence, introducing the extra parameter $\Lambda_{Y}$ seems unnatural. We include it because of its connection to backward SDEs and also since it is used in~\citet{chopin2023computationaldoobshtransformsonline}, making our comparative analysis transferable to the sequential filtering problem considered therein.
    \end{remark}
    As made clear in the previous section, there are many other variational objectives that may be used as loss functions. Some of these have been explored before while others have not and we think that further exploration of this space of losses is an interesting avenue of future research.

\subsection{Relations Between and Interpretation of Selected Idealized Losses}\label{sec:loss_interpretation}
    Having selected loss functions with the correct optimum, we next interpret them further and discuss their optimization landscape. 
    Applying Girsanov's theorem to the equivalent measures $\mathbb P^{u,y}$ and $\mathbb P^{\star,y}$ shows that
    \begin{align}
    \operatorname{KL}(\mathbb P^{u,y}|\mathbb P^{\star,y})
    =
    \frac{1}{2}
    \ev_{\mathbb P^{u,y}}\left[
    \int_0^T
    \|u^y-u^{\star,y}\|^2(s,X_s)
    \dd s
    \right]
    \end{align}
    and
    \begin{align}
    \operatorname{KL}(\mathbb P^{\star,y}|\mathbb P^{u,y})
    =
    \frac{1}{2}
    \ev_{\mathbb P^{\star,y}}\left[
    \int_0^T
    \|u^y-u^{\star,y}\|^2(s,X_s)
    \dd s
    \right].
    \end{align}
    A proof sketch is given in Appendix~\ref{sec:proof_regression_interpretation}.
    Structurally, both $\operatorname{KL}$ directions are regressions towards the optimal control. However, they differ in the generating measure for the trajectories. The relative entropy loss tries to make the distance small in regions that are likely under the proposal and the cross entropy loss tries to make the distance small in regions that are likely under the posterior. This interpretation is consistent with what is known as the mode-seeking and mode-covering behavior.

    Next, we interpret the log-variance loss. Minimizing it amounts to contraction of the log weights. In particular, this penalizes large deviations from the mean in the log weight distribution and directly targets low-variance log weights. Moreover, the measure under which the variance is reduced is determined by the generating measure $\mathbb P^{v,y}$. Similarly to the two KL directions, the log-variance loss can therefore plausibly exhibit both mode-seeking and mode-covering behavior depending on the choice of $v$.

    With the specific choice $v^y = u^y$, i.e., simulating trajectories under the current control, we have the connection $K_u''(0) = \operatorname{Var}_{\mathbb P^{u,y}} (V_{u,y})$. While this is a natural choice, it also implies a non-trivial loss landscape in the following sense: The loss can be reduced in the \enquote{intended} way by making the log weights nearly constant across regions relevant to the posterior, but also in an \enquote{unintended} way by choosing a control $u^y$ that concentrates or collapses sampling to regions where the log weights vary little, potentially leaving posterior-relevant regions undersampled. While this collapse mechanism does not yield a global optimum, we anticipate that it can become problematic for practical optimization where it may lead to local minima. A related issue involving unstable feedback from parameter-dependent forward trajectories has been discussed in the FBSDE context, see~\citet{cheng2026deeptruncatedfbsdemethod}. A common solution is to \textit{detach} gradients (i.e., artificially remove them during backpropagation) through $u^y$ when using it as a generator. This trick is known as a semi-gradient, and we will compare both attached and detached variants.
    
    Finally,~\citet[Prop.~4.3]{nusken2023solvinghighdimensionalhamiltonjacobibellmanpdes} reveals an interesting connection between the relative entropy and log-variance loss. If $v^y$ is selected as $u^y$ in the log-variance after differentiation (which can be implemented with a \enquote{detach} operation), the gradient coincides with that of the relative entropy loss up to a constant. However, their Monte Carlo gradient estimators can have very different variances, which is important for practical optimization.  

\subsection{Empirical Loss Functions}\label{sec:empirical_loss_functions}
    The loss functions above were presented in terms of expectations with respect to the unnormalized log weights $V_{u,y}$. In this section we describe how these losses are approximated and computed for numerical use. First, the random variable $V_{u,y}$ can be sampled under $\mathbb P^{v,y}$ as
    \begin{align}
        V_{u,y}
        &=\int_0^T
        \bigg[(u^y)^\top v^y-\frac12(u^y)^\top u^y\bigg](t,X_t)\dd t
        +
        \int_0^T
        u^y(t,X_t)^\top\dd W_t^{v,y}
        -
        \sum_{i=1}^N \log g_i(y_i\mid X_{t_i}),
    \end{align}
    where $W^{v,y}$ is a $\mathbb P^{v,y}$-Brownian motion. To obtain implementable loss functions, we estimate the outer expectation over $\mathbb P^Y$ with $M$ observation sequences $y^{(m)}\sim \mathbb P^Y$ and the inner expectation with $B$ realizations $\omega^{(m,b)}\sim \mathbb P^{v,y^{(m)}}$, giving strong solutions $x^{(m,b)}:=X(\omega^{(m,b)})$. With this, we can compute samples of $V_{u,y^{(m)}}$ under $\mathbb P^{v,y^{(m)}}$, writing $y=y^{(m)}$ to simplify notation, as
    \begin{align}
        V_{u,y}^{(m,b)} &= \int_0^T
        \bigg[(u^y)^\top v^y-\frac12(u^y)^\top u^y\bigg]\Big(t,x_t^{(m,b)}\Big)\dd t\\
        &+
        \left(
        \int_0^T
        u^y(t,X_t)^\top\dd W_t^{v,y}
        \right)\Big(\omega^{(m,b)}\Big)
        -
        \sum_{i=1}^N \log g_i\Big(y_i\mid x_{t_i}^{(m,b)}\Big).
    \end{align}
    Using this, the empirical relative entropy loss we use can be written
    \begin{align}
        \widehat{\mathcal L^\re}
        &:=
        \frac1M\sum_{m=1}^M\frac1B\sum_{b=1}^B
        \left(V_{u,y}^{(m,b)} -
        \left(
        \int_0^T
        u^{y}(t,X_t)^\top\dd W_t^{u,y}
        \right)\Big(\omega^{(m,b)}\Big)\right),
    \end{align}
    using $v^y = u^y$. To justify dropping the Itô integral from $V_{u,y}$,
    we assume for this loss that
    \begin{align}\label{eqn:relative-entropy-control-energy}
        \ev_{\mathbb P^Y}\!\left[
        \ev_{\mathbb P^{u,Y}}\!\left[
        \int_0^T\lVert u^Y(t,X_t)\rVert^2\dd t
        \right]\right]<\infty.
    \end{align}
    The integral is then square-integrable with mean zero for
    $\mathbb P^Y$-almost every $y$, and its outer expectation is zero as
    well. Thus dropping it does not affect the idealized loss. This condition
    is stronger than the almost-sure energy condition in the definition of
    $\mathcal U$; bounded controls on a finite time horizon satisfy it.
    \begin{remark}
        Excluding the Itô integral term is not an obvious choice, since in the finite sample approximation it is not 0 and it may be the case that it acts as a control variate for the derivative and thus reduces the variance of the loss. There have been explorations of variations of this type that reduce the variance, such as including the Itô term or artificial detach operations, see~\citet{Xu_controlvariate} and~\citet{zhou2021controlvariate}. We tested these variants and found that they were indeed able to reduce the variance of gradients. However, the impact on performance in terms of our metrics was not convincing enough to include them in the comparison.
    \end{remark}
    The cross entropy loss requires simulation from the posterior measure $\mathbb P^{\star,y}$, which is the object we are trying to find. We address this by changing measure to $\mathbb P^{u,y}$ and introducing the Radon--Nikodym correction $\frac{\d \mathbb P^{\star,y}}{\d \mathbb P^{u,y}}=\exp(\ell_{u,y})$, which is known only up to the unknown normalization constant. We therefore self-normalize the correction factors, following, e.g.,~\citet{bornschein2015reweightedwakesleep}. The empirical cross entropy loss is then
    \begin{align}
        \widehat{\mathcal L_v^{\ce}}
        &:=
        \frac{-1}{M}\sum_{m=1}^M\sum_{b=1}^BC^{(m, b)}V_{u,y}^{(m,b)},\quad C^{(m, b)} = \mathtt{detach}\left(\frac{\exp\Big(-V_{u,y}^{(m,b)}\Big)}{\sum_{\ell=1}^B\exp\Big(-V_{u,y}^{(m,\ell)}\Big)}\right),
    \end{align}
    with $v^y=\bar u^y$. Here, $\bar u^y$ indicates that the parameters of $u^y$ have been detached. The gradients of $C^{(m,b)}$ are cut off in the same way. Self-normalization controls the scale of the gradients, which can stabilize training. However, this comes at the cost of making the finite sample loss estimator biased.
    
    Next, for the empirical log-variance loss, we use
    \begin{align}
        \widehat{\mathcal L_v^{\logvar}}
        &:=
        \frac{1}{M}\sum_{m=1}^{M}
        \frac{1}{B-1}
        \sum_{b=1}^B
        \left(
        V_{u,y}^{(m,b)}- \frac1B\sum_{\ell=1}^BV_{u,y}^{(m,\ell)}
        \right)^2
    \end{align}
    where we consider the two variants $v^y= u^y$ and $v^y =\bar u^y$. We refer to these as the attached and detached log-variance losses respectively. We also consider a third variant, which we call the weighted log-variance loss:
    \begin{align}
        \widehat{\mathcal L_v^{\wlogvar}}
        &:=\frac12\widehat{\mathcal L_v^{\logvar}} +
        \frac{1}{2M}\sum_{m=1}^{M}
        \sum_{b=1}^B
        C^{(m, b)}\left(
        V_{u,y}^{(m,b)}-\sum_{\ell=1}^BC^{(m,\ell)}V_{u,y}^{(m,\ell)}
        \right)^2,
    \end{align}
    where we use $v^y= \bar u^y$. The second term in this loss has connections to $\operatorname{Var}_{\mathbb P^{\star,y}}\left(V_{u,y}\right) = K_u''(1)$, i.e., evaluation of the variance of log weights under the posterior measure. Similarly to the cross entropy loss, this is done by simulation under $\bar u^y$ and correction with the Radon--Nikodym derivative between the measures. This term uses self-normalization and therefore makes the same stability/bias trade-off as $\widehat{\mathcal L_v^{\ce}}$.
    \begin{remark}
        We also tried to use the self-normalized posterior-side log-variance as a loss function in isolation. This performed poorly and failed to converge in more difficult test cases, so we exclude it from the experimental section.
    \end{remark}
    Finally, for the empirical moment loss, we use
    \begin{align}
        \widehat{\mathcal L_v^{\moment}}
        &:=
        \frac{1}{M}\sum_{m=1}^{M}
        \frac{1}{B}\sum_{b=1}^{B}
        \left(
        V_{u,y}^{(m,b)} - \Lambda\Big(y\Big)
        \right)^2.
    \end{align}
    Here we also consider the two variants $v^y = u^y$ and $v^y=\bar u^y$, called the attached and detached moment losses respectively.

    Theoretical properties of a subset (relative entropy, log-variance and moment) of our empirical estimators have been analyzed in~\citet{nusken2023solvinghighdimensionalhamiltonjacobibellmanpdes}. Their analysis includes gradient variance at the optimum, whether the optimum is correct and a notion of stability under tensorization (increasing dimension). Of the losses considered, the log-variance is the only one that possesses favorable properties in all of these categories.

    Finally, the SDEs and integrals appearing in the continuous-time objectives must be approximated numerically. We use Euler--Maruyama for simulation and the corresponding left-endpoint rule for the integrals, with step size 0.01. Thus, the reported numerical losses and importance weights are finite-step approximations of their continuous-time counterparts and may exhibit discretization error. In particular, the zero-variance property of the analytical optimal control holds exactly in continuous time and need not hold exactly after discretization.

\section{Training Paradigms for Multiple Observations}\label{sec:training_paradigms}
    The loss functions in the previous section define objectives for optimization of the controlled importance sampling SDE. With several observations, there are two natural ways to apply these objectives. The first is to train with complete trajectories from time $0$ to $T$, which we refer to as the \textit{full} approach. This is how the loss functions were presented in the previous section. The second way is to exploit the recursive nature of Doob's $h$-transform and train on one inter-observation interval at a time, which we refer to as the \textit{recursive} approach. Comparing these approaches is of interest because it is not a priori clear whether it is better to solve one large and difficult optimization problem or to split it into several smaller connected optimization problems that are solved sequentially. Both approaches are described in this section.

\subsection{Full Training of the Control}
    This is a direct application of the loss functions from the previous section. Concretely, write $y_{i:N}:=(y_i,\dots,y_N)$ for the observations from time $t_i$ onward, introduce neural networks $u_i^{\theta}:[t_{i-1}, t_i)\times \mathbb R^d\times \mathbb R^{m\times (N+1-i)}\to\mathbb R^{d'}$, where $m$ is the dimension of a (possibly embedded) observation. We use the shorthand
    \begin{align}
        u_i^{\theta,y}(t,x):=u_i^\theta(t,x,y_{i:N}).
    \end{align}
    By $u^{\theta,y}$ we denote the concatenation of the functions $u_i^{\theta,y}$ over the time intervals. This structurally encodes the fact that the optimal control only depends on future observations. We then train with any of the proposed loss functions in the previous section until convergence. The same network sizes and training parameters are used for all methods, scaling the width of the networks linearly with state dimension and keeping the number of hidden layers small (we use 2). We found training to be more stable when scaling width rather than depth. For further architectural and training details we refer to Appendix~\ref{sec:network_architecure}.
    \begin{remark}
        The moment loss additionally requires a neural network
        $\Lambda^\theta:\mathbb R^{m\times N}\to\mathbb R$
        approximating the expected negative log importance weight
        conditional on the observation sequence. Its parameters are
        optimized jointly with those of the control.
    \end{remark}

\subsection{Recursive Training of the Control}
    To perform recursive training, we use the recursion and local Doob's transform as implied by~\eqref{eqn:h_local_ev}. Concretely, parameterize neural networks $V_i^\theta: \mathbb R^d\times \mathbb R^{m\times (N+1-i)}\to\mathbb R$, for $i=1,\dots, N$, and use the shorthand
    \begin{align}
        V_i^{\theta,y}(x):=V_i^\theta(x,y_{i:N}).
    \end{align}
    These networks are trained to approximate
    \begin{align}
        V_i^{\star,y}(x) := -\log h_i^y(t_{i-1},x),
    \end{align}
    i.e., the negative logarithm of the recursive factor in~\eqref{eqn:h_local_ev}. This object is the negative log-likelihood of future observations given the state of the process at the current observation. With these approximators, we are able to stop the recursion and consider local inter-observation problems sequentially.

    Assume that we have access to $V_{i+1}^{\theta,y}\approx V_{i+1}^{\star,y}$ (we have $V_{N+1}^{\theta,y}\equiv0$ to start the recursion). Substituting this into~\eqref{eqn:h_local_ev}, we get for $t\in [t_{i-1},t_i]$
    \begin{align}\label{eqn:value_nn_recursion}
        \tilde h_i(t,x)
        =
        \ev_{\mathbb P}
        \left[
        g_i(y_i\mid X_{t_i})\exp\big(-V_{i+1}^{\theta,y}(X_{t_i})\big)
         \,\middle|\, X_{t}=x\right],
    \end{align}
    with $\tilde h_i(t,x) = h_i^y(t,x)$ if the neural approximation $V_{i+1}^{\theta,y}$ is exact. This defines a Doob transform on the interval that fuses the observation at time $t_i$ with all future observations, as summarized by $V_{i+1}^{\theta,y}$.
    
\begin{figure}[t]
        \centering
        \begin{tikzpicture}[
          >=Latex,
          node/.style={draw, rounded corners=2pt, inner sep=3pt, align=center},
          u/.style={node, fill=gray!10},
          v/.style={node, fill=gray!10},
          dep/.style={->, line width=0.8pt},
          faint/.style={gray!45},
          tl/.style={line width=0.7pt, gray!55},
          hi/.style={line width=2.2pt},
        ]

        \tikzset{
          pics/useg/.style args={#1/#2}{
            code={
              \def\W{2.2}
              \def\H{0.0}

              \foreach \i in {0,1,2,3,4}{
                \coordinate (p\i) at ({\i*\W/4},\H);
              }

              \draw[tl] (p0)--(p4);
              \foreach \i in {0,1,2,3,4}{
                \draw[tl] (p\i) ++(0,-0.08) -- ++(0,0.16);
              }

              \pgfmathtruncatemacro{\ii}{#1}
              \pgfmathtruncatemacro{\km}{\ii-1}

              \draw[line width=1pt, red] (p\km) -- (p\ii);

                \ifnum\ii<4\relax
                  \node[circle, fill=black, inner sep=1.2pt] at (p\ii) {};
                \fi
            }
          }
        }

        \tikzset{
          pics/vseg/.style args={#1/#2}{
            code={
              \def\W{2.2}
              \def\H{0.0}

              \foreach \i in {0,1,2,3,4}{
                \coordinate (p\i) at ({\i*\W/4},\H);
              }

              \draw[tl] (p0)--(p4);
              \foreach \i in {0,1,2,3,4}{
                \draw[tl] (p\i) ++(0,-0.08) -- ++(0,0.16);
              }

              \pgfmathtruncatemacro{\ii}{#1}
              \pgfmathtruncatemacro{\km}{\ii-1}

              \draw[line width=1.1pt] (p\km) -- (p\ii);

              \node[circle, fill=red, inner sep=1.2pt] at (p\km) {};

                \ifnum\ii<4\relax
                  \node[circle, fill=black, inner sep=1.2pt] at (p\ii) {};
                \fi
            }
          }
        }

        \def\dx{-3.2}
        \coordinate (C4) at (0,0);
        \coordinate (C3) at (\dx,0);
        \coordinate (C2) at (2*\dx,0);
        \coordinate (C1) at (3*\dx,0);

        \node[u] (u4) at ($(C4)+(0,1.4)$) {$u_4^\theta$};
        \node[u] (u3) at ($(C3)+(0,1.4)$) {$u_3^\theta$};
        \node[u] (u2) at ($(C2)+(0,1.4)$) {$u_2^\theta$};
        \node[u] (u1) at ($(C1)+(0,1.4)$) {$u_1^\theta$};

        \node[v] (v4) at ($(C4)+(0,-0.2)$) {$V_4^\theta$};
        \node[v] (v3) at ($(C3)+(0,-0.2)$) {$V_3^\theta$};
        \node[v] (v2) at ($(C2)+(0,-0.2)$) {$V_2^\theta$};
        \node[v] (v1) at ($(C1)+(0,-0.2)$) {$V_1^\theta$};


        \draw[dep] (u4) -- (v4);                 
        \draw[dep] (v4) -- (u3);                 
        \draw[dep] (u3) -- (v3);                 
        \draw[dep] (v4) -- (v3);   

        \draw[dep] (v3) -- (u2);                 
        \draw[dep] (u2) -- (v2);                 
        \draw[dep] (v3) -- (v2);   

        \draw[dep] (v2) -- (u1);                 
        \draw[dep] (u1) -- (v1);                 
        \draw[dep] (v2) -- (v1);   

        \pic at ($(u4.north)+(-1,0.55)$) {useg={4/$(t_3,t_4]$}};
        \pic at ($(u3.north)+(-1,0.55)$) {useg={3/$(t_2,t_3]$}};
        \pic at ($(u2.north)+(-1,0.55)$) {useg={2/$(t_1,t_2]$}};
        \pic at ($(u1.north)+(-1,0.55)$) {useg={1/$(t_0,t_1]$}};

        \pic at ($(v4.south)+(-1,-0.55)$) {vseg={4/$[t_3,t_4]$}};
        \pic at ($(v3.south)+(-1,-0.55)$) {vseg={3/$[t_2,t_3]$}};
        \pic at ($(v2.south)+(-1,-0.55)$) {vseg={2/$[t_1,t_2]$}};
        \pic at ($(v1.south)+(-1,-0.55)$) {vseg={1/$[t_0,t_1]$}};

        \tikzset{
          trainpath/.style={
            line width=7pt,
            opacity=0.18,
            draw=black,
            line cap=round,
            line join=round,
            postaction={
              decorate,
              decoration={
                markings,
                mark=at position 0.55 with {\arrow{Latex}}
              }
            }
          }
        }

        \coordinate (W0) at ($(u4.south)+(0.0,-0.15)$);
        \coordinate (W1) at ($(v4.north)+(0.0, 0.15)$);
        \coordinate (W2) at ($(u3.south)+(0.0,-0.15)$);
        \coordinate (W3) at ($(v3.north)+(0.0, 0.15)$);
        \coordinate (W4) at ($(u2.south)+(0.0,-0.15)$);
        \coordinate (W5) at ($(v2.north)+(0.0, 0.15)$);
        \coordinate (W6) at ($(u1.south)+(0.0,-0.15)$);
        \coordinate (W7) at ($(v1.north)+(0.0, 0.15)$);

        \coordinate (W0a) at ($(W0)+( 0,0)$);
        \coordinate (W1a) at ($(W1)+( -0.55,0)$);
        \coordinate (W2a) at ($(W2)+( 0.55,0)$);
        \coordinate (W3a) at ($(W3)+( -0.55,0)$);
        \coordinate (W4a) at ($(W4)+( 0.55,0)$);
        \coordinate (W5a) at ($(W5)+( -0.55,0)$);
        \coordinate (W6a) at ($(W6)+( 0.55,0)$);
        \coordinate (W7a) at ($(W7)+( 0,0)$);

        \end{tikzpicture}

        \caption{Illustration of the recursive training approach. The components being trained are shown in red, and those used but kept fixed are shown in black.}
        \label{fig:training_decomposition}
    \end{figure}
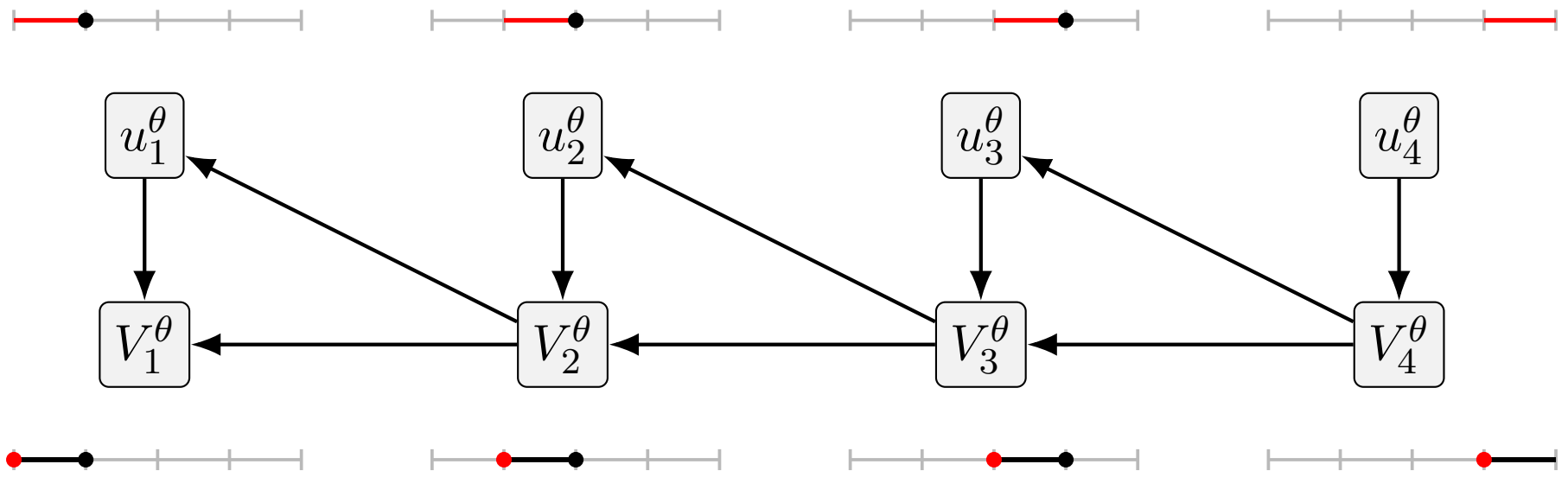

    We can use this \enquote{local} $h$-transform to train the controller $u_i^{\theta,y}$ on the interval $[t_{i-1},t_i]$ using any of the loss functions in the previous section. As in Section~\ref{sec:empirical_loss_functions}, let \(m=1,\ldots,M\) index the outer samples (observations and initial states, sampled jointly) and \(b=1,\ldots,B\) index the conditional Brownian realizations. Sampling the local variant \((V_{u,y})_i\) of \(V_{u,y}\) under \(\mathbb P^{v,y}\) gives
    \begin{align}
        (V_{u,y})_i^{(m,b)} = &\int_{t_{i-1}}^{t_i}
        \bigg[\big(u^{\theta,y}\big)^\top v^y-\frac12\big(u^{\theta,y}\big)^\top u^{\theta,y}\bigg]\Big(s,x_s^{(m,b)}\Big)\dd s\\
        &+
        \left(
        \int_{t_{i-1}}^{t_i} u^{\theta,y}(s,X_s)^\top\dd W_s^{v,y}
        \right)\Big(\omega^{(m,b)}\Big)
        -\log g_i\Big(y_i\mid x_{t_i}^{(m,b)}\Big) + V_{i+1}^{\theta,y}\Big(x_{t_i}^{(m,b)}\Big),
    \end{align}
    where we again use $y= y^{(m)}$ for readability. While optimizing $u_i^\theta$, we use the same samples of $(V_{u,y})_i$ to train $V_i^{\theta,y}(x) \approx -\log \tilde h_i(t_{i-1},x)$. We use~\eqref{eqn:value_nn_recursion} as inspiration for the loss function for this quantity, taking care to perform averaging in natural units and not log space. This amounts to using importance sampling on~\eqref{eqn:value_nn_recursion} with $\mathbb P^{v,y}$. Concretely, the loss function for the potential is
    \begin{align}\label{eqn:potential_loss_function}
        \mathcal L_{\mathrm{pot}}
        &:=
        \frac1M\sum_{m=1}^M\Bigg(V_i^{\theta,y^{(m)}}\Big(x_{t_{i-1}}^{(m)}\Big)+\mathtt{detach}\Bigg( \log\Bigg(\frac1B\sum_{b=1}^B\exp\Big(-(V_{u,y})_i^{(m,b)}\Big)\Bigg)\Bigg)\Bigg)^2.
    \end{align}
    \begin{remark}\label{rem:biased_target}
        The detached target in~\eqref{eqn:potential_loss_function} is, strictly speaking, biased. However, the bias can be reduced reduced by increasing $B$ and using efficient controllers. To ensure that a sufficiently large value of $B$ is used in the experiments, an ablation is included.
    \end{remark}
    This completes the recursion and we can start over from $i-1$. The procedure is shown schematically in Figure~\ref{fig:training_decomposition}.

    \begin{remark}
        The functions $V_i^{\star,y}(x)$ are intrinsically linked with the optimal control perspective: they are exactly the \textit{value functions} evaluated at state $x$ and time $t_{i-1}$ for the fixed future observations $y_{i:N}$.
    \end{remark}
    \begin{remark}
        Unrolling the full recursion in~\eqref{eqn:h_local_ev} would avoid the approximation error introduced by using the trained value network from the previous recursion, but with memory cost growing quadratically in the number of future observations. The local recursion above is used for scalability.
    \end{remark}
    \begin{remark}
        The moment method offers an alternative to training a separate value network in the recursive approach. At the optimum, the auxiliary network $\Lambda_i$ coincides with the value function $V_i$, and could therefore be reused in the next recursion step without introducing an additional loss function. Away from the optimum, however, the two generally differ. We do not explore this alternative, as our experiments do not combine the moment method with recursive training.
    \end{remark}

\section{Experiments on Trajectory Smoothing}\label{sec:experiments}

    We benchmark selected empirical losses and training approaches for multiple observations on a variety of systems. First, we consider smoothing with a single terminal observation and scale the difficulty of the problem from linear and low-dimensional to nonlinear and high-dimensional. This allows us to benchmark and understand failure modes of the different empirical loss functions outlined in Section~\ref{sec:empirical_loss_functions}. We then compare the recursive and full training procedures described in Section~\ref{sec:training_paradigms} in the multi-observation case. In all cases, we compare with the bootstrap proposal $u = 0$ to establish a baseline. When the CD-SSM is linear-Gaussian, the analytical control is tractable and is used for comparison. A derivation of the analytical control expression for the linear-Gaussian case is given in Appendix~\ref{sec:analytical_control_derivation}. We use two main metrics to compare the different methods. The first is the \textit{relative effective sample size} (RESS), defined as
    \begin{align}
        \mathrm{RESS}
        =
        \frac{\left(\sum_{m=1}^M \tilde w^m\right)^2}
        {M \sum_{m=1}^M (\tilde w^m)^2},
    \end{align}
    given the unnormalized weights $\{\tilde w^m\}_{m=1}^M$. This metric roughly characterizes the proportion of samples that are meaningful samples from the posterior. We also compare how well the methods estimate the observation log-likelihood $\log L(y)$ using the estimator
    \begin{align}
        \widehat\ell_M(y) = \log \widehat L_M(y),
        \qquad \widehat L_M(y) = \frac{1}{M}\sum_{m=1}^M\tilde w^m, \qquad M= 1000.
    \end{align}

\subsection{Loss Function Benchmarks}\label{sec:choose_loss}
\begin{figure}[t]
        \centering
        \includegraphics[width=0.9\linewidth]{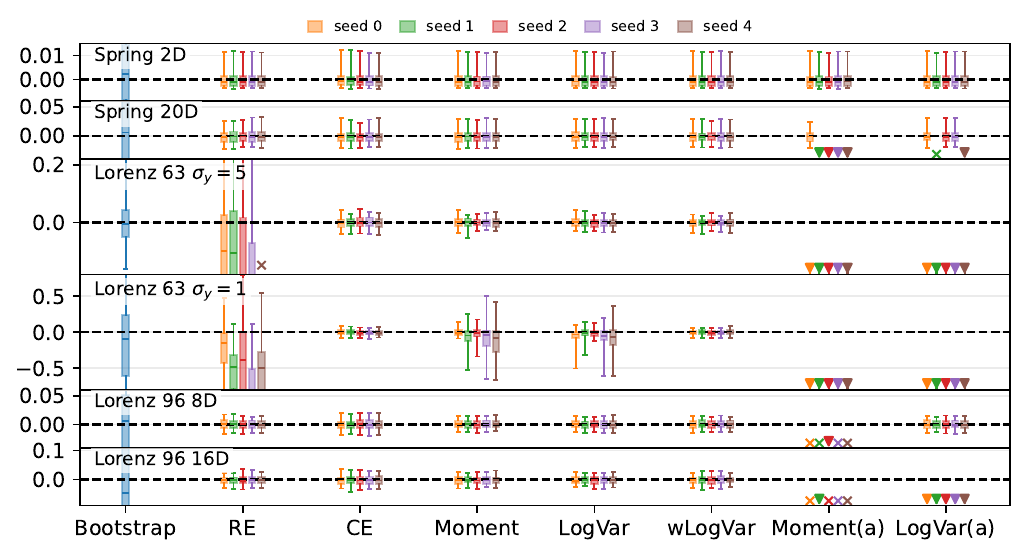}
        \caption{
            Bias of $\widehat\ell_M(y)$ estimated using 100 random observations. The reference value used to compute bias is computed using the Kalman filter when the model is linear-Gaussian and the bootstrap method with a large number ($10^7$) of samples otherwise. Different training seeds are shown in different colors. Arrows indicate that data falls outside of the axis limits and crosses indicate that some simulations diverged.
        }\label{fig:logz_esimates}
    \end{figure}

    We first benchmark selected objectives on increasingly difficult smoothing problems with a single observation. We use three state-space models: a linear spring-mass system and stochastic versions of the Lorenz 63 and 96 systems. These form a difficulty ladder, ranging from low-dimensional linear dynamics to higher-dimensional nonlinear dynamics. The systems are described in detail below:
    \begin{itemize}
        \item \textbf{Linear spring-mass system:}
            Inspired by~\citet{bagmark2026highdimensionalbayesianfilteringdeep}, we consider a linear system of $r=d/2$ damped masses coupled via springs. We set drift $f(x)=Ax$ and diffusion matrix $\sigma=\mathrm{I}_d$. The drift matrix $A$ is constructed as
            \begin{align}
                 A = \begin{bmatrix}
                     0 & \mathrm I_{r}\\
                     B & C
                 \end{bmatrix},
            \end{align}
            where $B$ and $C$ are matrices that parameterize forces due to springs and damping. Their coefficients are
            \begin{align}
                B_{ii} &= -\frac{k_i+ k_{i+1}}{m_i},\quad B_{i,i+1} = \frac{k_{i+1}}{m_i},\quad B_{i+1,i} =\frac{k_{i+1}}{m_{i+1}},\\
                C_{ii} &= -\frac{c_i+c_{i+1}}{m_i},\quad C_{ij} = 0\quad(i\neq j).
            \end{align}
            The parameters are drawn as $m_i \sim \mathcal U (0.8,1.2), k_i\sim \mathcal U(0.8,1.2)$, and $c_i\sim \mathcal U(0.15,0.25)$, and are thereafter held fixed. The sampled values are available in our repository. The observation models are Gaussian with $g_i(y\mid x) =  \mathcal N(y\mid H x, R)$ with $H = [\mathrm I_{r}\,0_{r}]$, $R = \sigma_y^2\mathrm I_{r}$ and $\sigma_y = 1$. Note that all state variables are coupled.

        \item \textbf{Lorenz 63 model:}
            We consider a stochastic variant of the Lorenz 63 system originally introduced by~\citet{deterministicNonperiodicFlow}. The system has a state dimension of $d=3$ and drift function
            \begin{align}
                f(x) = \begin{bmatrix}
                    \alpha (x_2 - x_1) \\
                    x_1(\rho - x_3) - x_2 \\
                    x_1 x_2 - \beta x_3
                \end{bmatrix}
            \end{align}
            with parameters $\rho = 28$, $\beta = 8/3$ and $\alpha = 10$. A diffusion constant $\sigma = 5 \mathrm I_{3}$ is used and the observation kernel is chosen as $g(y\mid x) = \mathcal N(y\mid x, R)$ with $R = \sigma_y^2\mathrm I_{3}$. The Lorenz 63 system is highly nonlinear, multimodal and chaotic, making the smoothing task particularly difficult.
        \item \textbf{Lorenz 96 model:}
            Finally, we consider a stochastic variant of the $d$-dimensional Lorenz 96 system introduced in~\citet{lor96}. Its drift function $f(x)$ has components
            \begin{align}
                (f(x))_i = (x_{i+1}- x_{i-2})x_{i-1} - x_i + F, \quad i=1,\dots, d,
            \end{align}
            where all indices are interpreted modulo $d$. We set $F = 8$. To introduce stochasticity, we add a diagonal diffusion matrix $\sigma = \mathrm{I}_d$. The observation function directly observes every fourth coordinate with standard deviation $\sigma_y = 1$.

    \end{itemize}
    The processes are observed at time $T= t_1 = 1$ in the spring-mass and Lorenz 96 systems and at time $1.5$ in the Lorenz 63 system. The initial condition is chosen as $x_0 = 0_d$ for all systems.
    We consider two variants of each system. For the spring model, we consider $d=2$ and $d = 20$. For the Lorenz 63 system, we use observation noise $\sigma_y = 5$ and $\sigma_y = 1$. Finally, for the Lorenz 96 system, we consider $d = 8$ and $d=16$.
    The RESS results are shown in Table~\ref{tab:scale_nonlinearity_ess}, and the accuracy of $\widehat\ell_M(y)$ is shown in Figure~\ref{fig:logz_esimates}.
    \begin{table}[t]
        \centering
        \setlength{\tabcolsep}{3pt}
        \begin{tabular}{lcccccc}
        \toprule
        Method & Spring $d=2$ & Spring $d=20$ & L63 $\sigma_y = 5$ & L63 $\sigma_y = 1$ & L96 $d=8$ & L96 $d=16$ \\
        \midrule
        \multicolumn{7}{c}{Mean RESS $\uparrow$ ($\times 100$)} \\
        \midrule
        \texttt{Bootstrap} & $72.0$ & \cellcolor[rgb]{1.000,1.000,1.000}$4.35$ & \cellcolor[rgb]{0.960,0.976,1.000}$15.9$ & \cellcolor[rgb]{1.000,1.000,1.000}$0.650$ & \cellcolor[rgb]{1.000,1.000,1.000}$14.6$ & \cellcolor[rgb]{1.000,1.000,1.000}$1.66$ \\
        $\re$ & $99.8_{\pm 0.0}$ & \cellcolor[rgb]{0.933,0.960,1.000}$95.9_{\pm 0.6}$ & \cellcolor[rgb]{1.000,1.000,1.000}-- & \cellcolor[rgb]{0.943,0.966,1.000}$4.15_{\pm 1.31}$ & \cellcolor[rgb]{0.900,0.940,1.000}$93.5_{\pm 0.4}$ & \cellcolor[rgb]{0.900,0.940,1.000}$81.7_{\pm 1.9}$ \\
        $\ce$ & $99.8_{\pm 0.0}$ & \cellcolor[rgb]{0.867,0.920,1.000}$97.2_{\pm 0.1}$ & \cellcolor[rgb]{0.880,0.928,1.000}$68.1_{\pm 1.1}$ & \cellcolor[rgb]{0.829,0.897,1.000}$39.0_{\pm 1.4}$ & \cellcolor[rgb]{0.950,0.970,1.000}$92.3_{\pm 0.3}$ & \cellcolor[rgb]{0.933,0.960,1.000}$75.0_{\pm 0.9}$ \\
        $\moment$ & $99.8_{\pm 0.0}$ & \cellcolor[rgb]{0.900,0.940,1.000}$96.5_{\pm 1.4}$ & \cellcolor[rgb]{0.840,0.904,1.000}$72.9_{\pm 1.1}$ & \cellcolor[rgb]{0.857,0.914,1.000}$26.4_{\pm 5.4}$ & \cellcolor[rgb]{0.800,0.880,1.000}$\mathbf{94.1}_{\pm 0.2}$ & \cellcolor[rgb]{0.833,0.900,1.000}$82.1_{\pm 0.6}$ \\
        $\logvar$ & $99.8_{\pm 0.0}$ & \cellcolor[rgb]{0.800,0.880,1.000}$\mathbf{97.8}_{\pm 0.2}$ & \cellcolor[rgb]{0.840,0.904,1.000}$72.9_{\pm 1.3}$ & \cellcolor[rgb]{0.886,0.931,1.000}$24.7_{\pm 7.0}$ & \cellcolor[rgb]{0.800,0.880,1.000}$\mathbf{94.1}_{\pm 0.1}$ & \cellcolor[rgb]{0.800,0.880,1.000}$\mathbf{82.3}_{\pm 0.9}$ \\
        $\wlogvar$ & $99.8_{\pm 0.0}$ & \cellcolor[rgb]{0.833,0.900,1.000}$97.7_{\pm 0.1}$ & \cellcolor[rgb]{0.800,0.880,1.000}$\mathbf{74.4}_{\pm 1.2}$ & \cellcolor[rgb]{0.800,0.880,1.000}$\mathbf{41.5}_{\pm 2.1}$ & \cellcolor[rgb]{0.800,0.880,1.000}$\mathbf{94.1}_{\pm 0.1}$ & \cellcolor[rgb]{0.867,0.920,1.000}$81.9_{\pm 0.6}$ \\
        $\momenta$ & $99.8_{\pm 0.0}$ & \cellcolor[rgb]{0.967,0.980,1.000}$19.2_{\pm 42.7}$ & \cellcolor[rgb]{1.000,1.000,1.000}$3.24_{\pm 1.16}$ & \cellcolor[rgb]{0.971,0.983,1.000}$2.61_{\pm 0.49}$ & \cellcolor[rgb]{1.000,1.000,1.000}-- & \cellcolor[rgb]{1.000,1.000,1.000}-- \\
        $\logvara$ & $99.8_{\pm 0.0}$ & \cellcolor[rgb]{1.000,1.000,1.000}-- & \cellcolor[rgb]{0.920,0.952,1.000}$38.4_{\pm 21.5}$ & \cellcolor[rgb]{0.914,0.949,1.000}$5.00_{\pm 0.82}$ & \cellcolor[rgb]{0.850,0.910,1.000}$94.0_{\pm 0.2}$ & \cellcolor[rgb]{0.967,0.980,1.000}$29.9_{\pm 11.9}$ \\
        \midrule
        \multicolumn{7}{c}{Mean $\operatorname{sd}(\hat{\ell}_{1000})$ $\downarrow$ ($\times 100$)} \\
        \midrule
        \texttt{Bootstrap} & $2.11$ & \cellcolor[rgb]{0.967,0.980,1.000}$21.7$ & \cellcolor[rgb]{0.960,0.976,1.000}$10.7$ & \cellcolor[rgb]{1.000,1.000,1.000}$83.8$ & \cellcolor[rgb]{1.000,1.000,1.000}$9.94$ & \cellcolor[rgb]{1.000,1.000,1.000}$35.3$ \\
        $\re$ & $0.133_{\pm 0.001}$ & \cellcolor[rgb]{0.933,0.960,1.000}$0.653_{\pm 0.049}$ & \cellcolor[rgb]{1.000,1.000,1.000}-- & \cellcolor[rgb]{0.943,0.966,1.000}$26.4_{\pm 5.0}$ & \cellcolor[rgb]{0.933,0.960,1.000}$0.825_{\pm 0.025}$ & \cellcolor[rgb]{0.900,0.940,1.000}$1.50_{\pm 0.10}$ \\
        $\ce$ & $0.137_{\pm 0.002}$ & \cellcolor[rgb]{0.867,0.920,1.000}$0.531_{\pm 0.006}$ & \cellcolor[rgb]{0.880,0.928,1.000}$2.30_{\pm 0.22}$ & \cellcolor[rgb]{0.829,0.897,1.000}$4.29_{\pm 0.18}$ & \cellcolor[rgb]{0.967,0.980,1.000}$0.908_{\pm 0.017}$ & \cellcolor[rgb]{0.933,0.960,1.000}$1.83_{\pm 0.05}$ \\
        $\moment$ & $0.131_{\pm 0.000}$ & \cellcolor[rgb]{0.900,0.940,1.000}$0.595_{\pm 0.114}$ & \cellcolor[rgb]{0.840,0.904,1.000}$1.96_{\pm 0.05}$ & \cellcolor[rgb]{0.886,0.931,1.000}$8.48_{\pm 2.27}$ & \cellcolor[rgb]{0.867,0.920,1.000}$0.790_{\pm 0.013}$ & \cellcolor[rgb]{0.833,0.900,1.000}$1.47_{\pm 0.03}$ \\
        $\logvar$ & $0.131_{\pm 0.000}$ & \cellcolor[rgb]{0.800,0.880,1.000}$\mathbf{0.478}_{\pm 0.017}$ & \cellcolor[rgb]{0.840,0.904,1.000}$1.96_{\pm 0.07}$ & \cellcolor[rgb]{0.857,0.914,1.000}$7.94_{\pm 2.33}$ & \cellcolor[rgb]{0.833,0.900,1.000}$0.786_{\pm 0.006}$ & \cellcolor[rgb]{0.800,0.880,1.000}$\mathbf{1.46}_{\pm 0.05}$ \\
        $\wlogvar$ & $0.131_{\pm 0.000}$ & \cellcolor[rgb]{0.833,0.900,1.000}$0.481_{\pm 0.012}$ & \cellcolor[rgb]{0.800,0.880,1.000}$\mathbf{1.87}_{\pm 0.07}$ & \cellcolor[rgb]{0.800,0.880,1.000}$\mathbf{4.07}_{\pm 0.26}$ & \cellcolor[rgb]{0.800,0.880,1.000}$\mathbf{0.785}_{\pm 0.007}$ & \cellcolor[rgb]{0.867,0.920,1.000}$1.48_{\pm 0.03}$ \\
        $\momenta$ & $0.131_{\pm 0.000}$ & \cellcolor[rgb]{1.000,1.000,1.000}-- & \cellcolor[rgb]{1.000,1.000,1.000}$29.2_{\pm 6.3}$ & \cellcolor[rgb]{0.971,0.983,1.000}$38.0_{\pm 4.0}$ & \cellcolor[rgb]{1.000,1.000,1.000}-- & \cellcolor[rgb]{1.000,1.000,1.000}-- \\
        $\logvara$ & $0.131_{\pm 0.000}$ & \cellcolor[rgb]{1.000,1.000,1.000}-- & \cellcolor[rgb]{0.920,0.952,1.000}$9.96_{\pm 8.31}$ & \cellcolor[rgb]{0.914,0.949,1.000}$25.1_{\pm 3.0}$ & \cellcolor[rgb]{0.900,0.940,1.000}$0.794_{\pm 0.010}$ & \cellcolor[rgb]{0.967,0.980,1.000}$9.64_{\pm 3.24}$ \\
        \bottomrule
        \end{tabular}
        \caption{RESS and standard deviation of the estimator $\hat \ell(y)$ for the different models. Values are averaged over 100 observation realizations. Standard deviations are then computed over 5 training attempts (seeds). To estimate the standard deviation of $\hat \ell(y)$, we first generate $M=1000$ importance weights and then construct $2000$ replicates of $\widehat\ell_M(y)$ by repeatedly sampling $M$ weights with replacement from this fixed set following the standard bootstrap procedure, see~\citet{bootstrapping}. Some values are missing as a result of numerical instability.}\label{tab:scale_nonlinearity_ess}
    \end{table}
    
    To interpret the results, it is useful to first discuss separately the losses that use proposal-side and posterior-side simulations. The proposal-side losses are $\re$, $\moment$ and $\logvar$ (the attached variants $\momenta$ and $\logvara$ performed poorly and are discussed later). Among these, $\logvar$ and $\moment$ directly prioritize low variance of the log importance weights by construction, and we observe that this leads to a low variance of the estimator $\widehat\ell_M(y)$. However, the losses in this category also risk substantial bias in $\hat \ell_M(y)$, as seen clearly in the Lorenz 63 model with $\sigma_y = 1$ and, specifically for $\re$, with $\sigma_y = 5$.
    
\begin{figure}[t]
        \centering
        \input{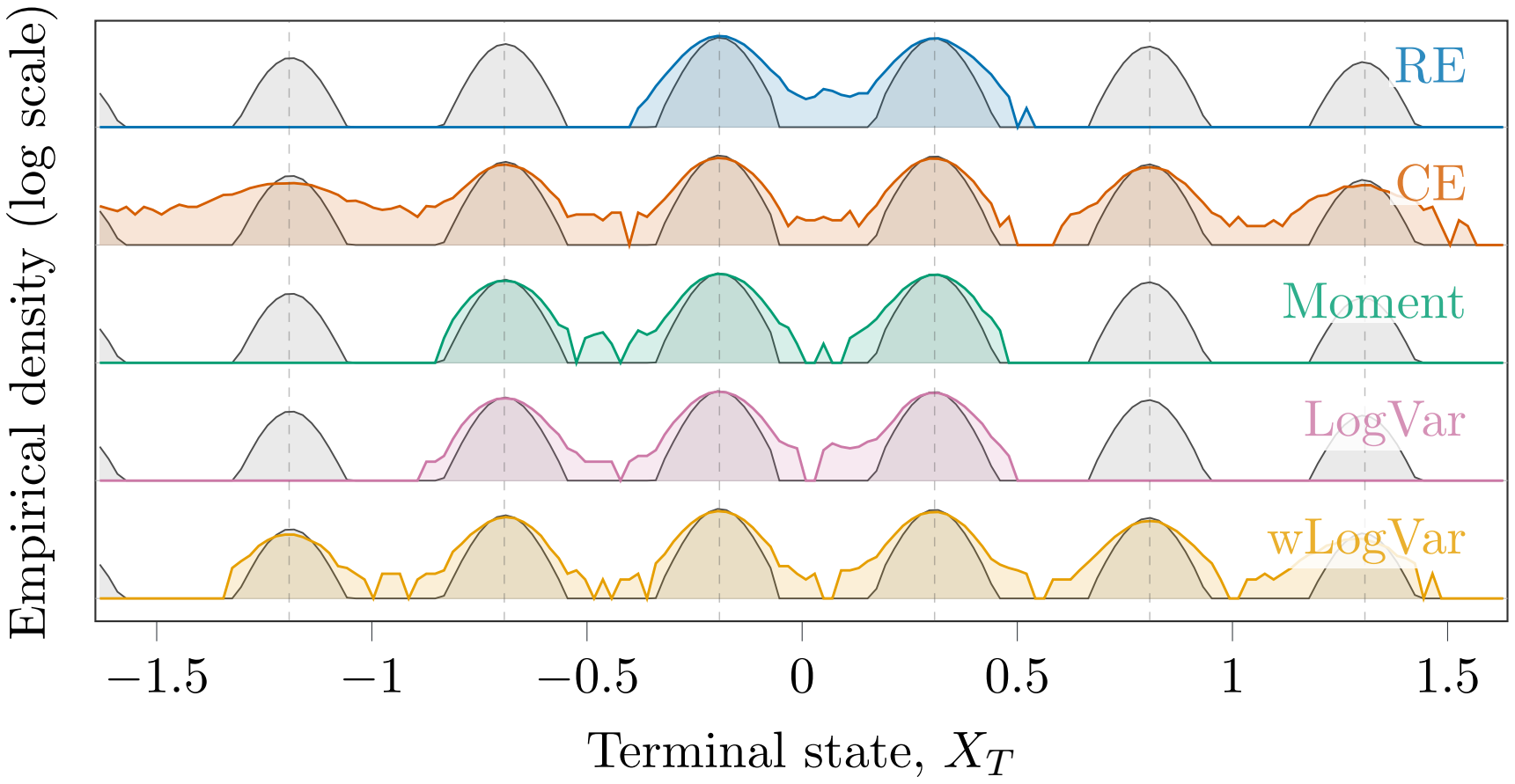}
        \caption{Support of the terminal-state distributions for the different objectives. Gray bands show the bootstrap approximation of the posterior ($2\cdot 10^6$ samples), while the colored overlays show the empirical terminal-state distributions produced by each method ($5\cdot 10^4$ samples). Densities are displayed on a (clipped) logarithmic scale.
        }
        \label{fig:von_mises}
    \end{figure}

    \noindent The posterior-side objectives include only the $\ce$ method. In our tests, this loss function consistently yields low-bias estimators, which is consistent with the mode-covering interpretation. However, the variance of $\widehat\ell_M(y)$ is larger than for some of the other losses.
    \begin{remark}
        We observed that the difference in variance was even larger when the single-sample estimators $\widehat\ell_1(y)$ were used. This is expected for the log-variance loss, since it minimizes precisely the variance of these single-sample estimators. We chose not to plot this noisier estimator because larger noise can more easily obscure estimator bias.
    \end{remark}
    To further examine the posterior- and proposal-side objectives and their connection to mode-covering versus mode-seeking behavior, we consider an additional one-dimensional multimodal example with dynamics
    \begin{align}
        \d X_t = X_t\dd t + 0.3\dd W_t, \quad X_0 = 0,\quad T = 1,
    \end{align}
    and a single observation with the von Mises observation model
    \begin{align}
        g_1(y\mid x)
        =
        \frac{1}{2\pi I_0(\kappa)}
        \exp\!\left(
            \kappa \cos\!\left(y - 4\pi x\right)
        \right),
        \qquad \kappa = 8.
    \end{align}
    Here, $I_0$ is the modified Bessel function of the first kind. The likelihood is periodic in $x$ with period $0.5$. We use the circular embedding $y\mapsto (\cos y,\sin y)$ for the observation. Empirical marginal distributions at the terminal time (with fixed observation) are shown in Figure~\ref{fig:von_mises} for different proposals.
    It is clear from the figure that $\ce$ has much wider support than the proposal-side objectives, which is consistent with importance weighting amplifying the training signal from sampled trajectories in underrepresented posterior modes. Among proposal-side objectives, $\logvar$ and $\moment$ support 3 modes, whereas $\re$ supports only 2. This may be unexpected in light of the \enquote{equal population-level gradients} observation in Section~\ref{sec:loss_interpretation} and it provides a clear example of how the empirical behavior of a loss can differ from its idealized population-level behavior. The better performance of $\logvar$ is consistent with~\cite{nusken2023solvinghighdimensionalhamiltonjacobibellmanpdes}, which shows that its finite-sample approximation has lower-variance gradients, potentially making optimization easier.

    These results illustrate the trade-off between the two choices of generating measure: proposal-side objectives achieve strong weight contraction but risk missing modes, whereas posterior-side training provides better mode coverage at the cost of higher estimator variance. The $\wlogvar$ loss combines proposal- and posterior-side weight contraction, achieving the best or near-best results in terms of variance and RESS. For the Lorenz 63 model with $\sigma_y = 1$, which appears to be the most challenging problem, it achieves the highest RESS and lowest variance. We attribute the success of this loss function to its support characteristics. As shown in Figure~\ref{fig:von_mises}, it has wide support and covers all 6 of the most central modes.

    We briefly discuss some of the less prominent methods. The $\moment$ objective performs similarly to $\logvar$ across the experiments. However, since it introduces a more complicated joint optimization problem without providing a clear empirical advantage, there appears to be little reason to prefer it over $\logvar$. The $\re$ objective is more prone to substantial log-likelihood underestimation than $\logvar$ and tends to produce higher-variance estimators in our experiments, making it less attractive for the importance-sampling applications considered here.
    
\begin{figure}[t]
        \centering
        \includegraphics[width=0.9\linewidth]{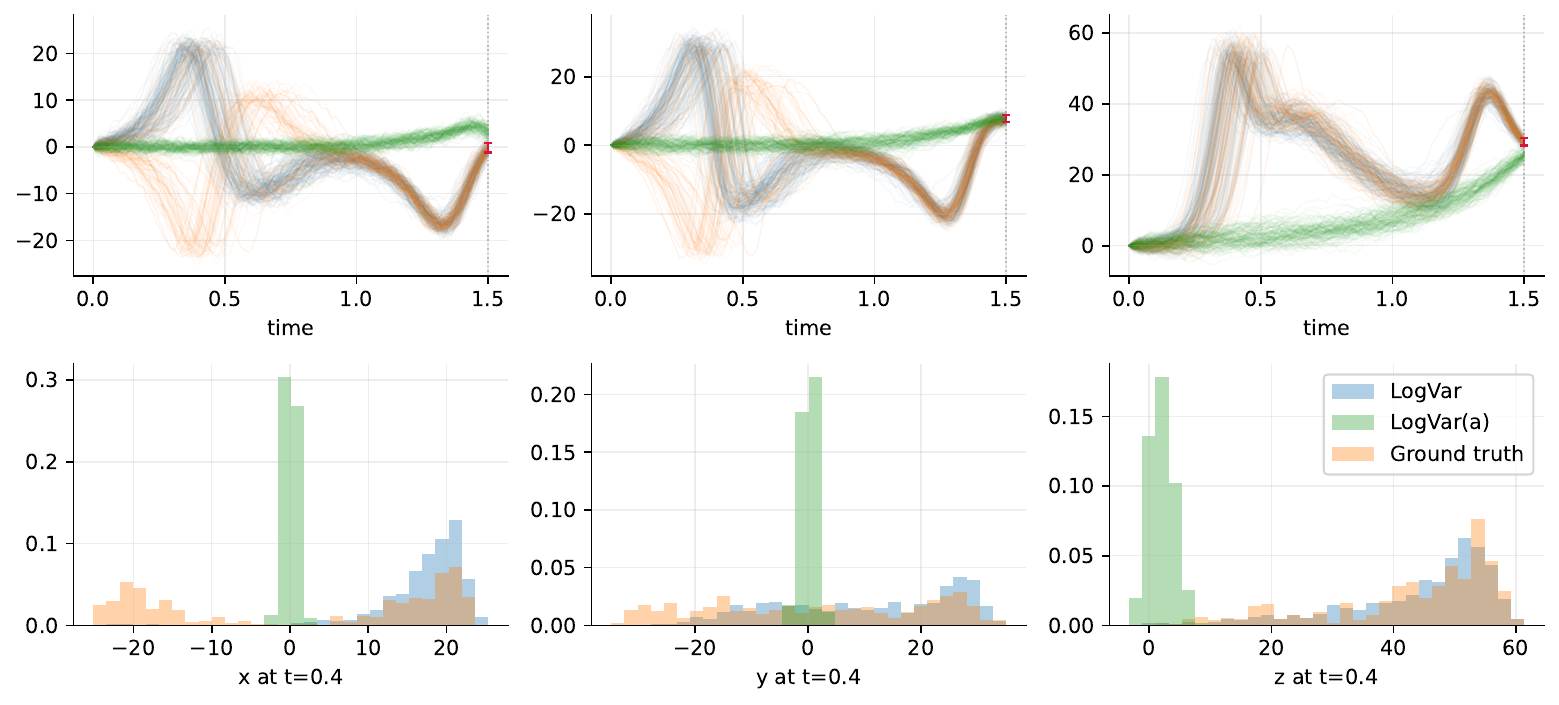}
        \caption{Failure mode of the attached log-variance loss (green). The top row shows generated trajectories in each dimension. The bottom row shows marginals at time $t = 0.4$. The log-variance loss (blue) is also plotted. The ground truth (orange) is obtained by resampling a weighted bootstrap ensemble of size $10^5$. The plotted proposals from $\logvara$ and $\logvar$ correspond to seed number 0 and 4 respectively in Figure~\ref{fig:logz_esimates}.}
        \label{fig:failure_modes}
    \end{figure}

    We also consider the attached variants, which perform substantially worse than their detached counterparts. We investigate the failure mode of $\logvara$ for the Lorenz 63 model with $\sigma_y = 1$. The generated trajectories shown in Figure~\ref{fig:failure_modes} lack any resemblance with the true posterior. This supports the hypothesis that the attached loss changes the objective in a way that collapses the proposal measure to a single thin mode of the state space, highlighting the importance of using semi-gradients in the optimization. Figure~\ref{fig:failure_modes} also includes one of the seeds for the $\logvar$ loss which produces estimators with wide boxplots. Although the log-variance loss generates plausible trajectories, it completely misses one of the modes, which explains its excessive bias and is consistent with the risk of mode omission identified in Figure~\ref{fig:von_mises}.
    
\FloatBarrier
\subsection{Choice of Training Paradigm for Multiple Observations}\label{sec:recursive_vs_full_results}
\FloatBarrier
    We next investigate training approaches in the multi-observation setting. To obtain a meaningful multi-observation smoothing problem, we consider settings in which the marginal state distribution depends appreciably on several nearby observations. To achieve this, we use 10 observations, separated by $0.2$ time units, with large observation noise. We consider three models: the spring-mass model ($d=10$, $\sigma_y = 1$), the Lorenz 63 model ($\sigma_y = 15$) and the Lorenz 96 model ($d=8$, $\sigma_y = 5$). In this comparison we specialize to the $\wlogvar$ loss. 
    
\begin{figure}[b]
        \centering
        \includegraphics[width=0.9\linewidth]{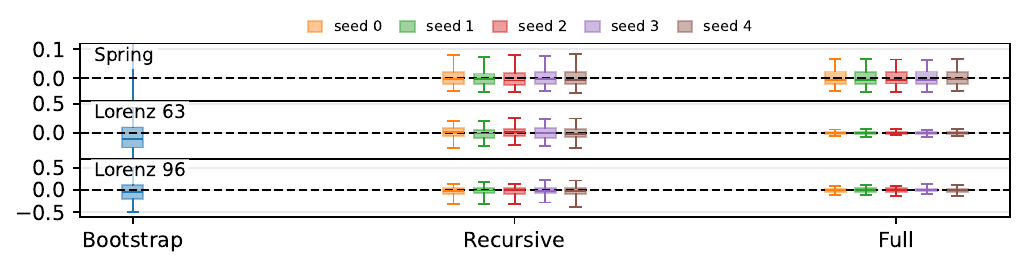}
        \caption{Bias of $\widehat\ell_M(y)$ estimated using 100 random observations. The reference value used to compute bias is computed using the Kalman filter when the model is linear-Gaussian and the bootstrap method with a large number ($10^7$) of samples otherwise. Different training seeds are shown in different colors.}\label{fig:logz_esimates_smo10}
    \end{figure}

    The RESS results are presented in Table~\ref{tab:scaling_observations_ess}, and the accuracy of $\hat \ell_M(y)$ is shown in Figure~\ref{fig:logz_esimates_smo10}. The full training approach outperforms the recursive one in terms of both RESS and log-likelihood estimation, with the performance difference being most pronounced in the Lorenz 63 model.
    \begin{table}[t]
        \centering
        \setlength{\tabcolsep}{3pt}
        \begin{tabular}{lccc}
        \toprule
        Method & Spring & Lorenz 63 & Lorenz 96 \\
        \midrule
        \multicolumn{4}{c}{Mean RESS $\uparrow$ ($\times 100$)} \\
        \midrule
        \texttt{Bootstrap} & \cellcolor[rgb]{1.000,1.000,1.000}$0.250$ & \cellcolor[rgb]{1.000,1.000,1.000}$1.90$ & \cellcolor[rgb]{1.000,1.000,1.000}$3.41$ \\
        Recursive & \cellcolor[rgb]{0.933,0.960,1.000}$79.4_{\pm 0.5}$ & \cellcolor[rgb]{0.900,0.940,1.000}$10.9_{\pm 1.0}$ & \cellcolor[rgb]{0.900,0.940,1.000}$10.1_{\pm 0.3}$ \\
        Full & \cellcolor[rgb]{0.867,0.920,1.000}$\mathbf{84.2}_{\pm 0.1}$ & \cellcolor[rgb]{0.800,0.880,1.000}$\mathbf{54.6}_{\pm 0.8}$ & \cellcolor[rgb]{0.800,0.880,1.000}$\mathbf{27.3}_{\pm 1.7}$ \\
        Analytic & \cellcolor[rgb]{0.800,0.880,1.000}$84.4$ &  &  \\
        \midrule
        \multicolumn{4}{c}{Mean $\operatorname{sd}(\hat{\ell}_{1000})$ $\downarrow$ ($\times 100$)} \\
        \midrule
        \texttt{Bootstrap} & \cellcolor[rgb]{1.000,1.000,1.000}$127$ & \cellcolor[rgb]{1.000,1.000,1.000}$29.7$ & \cellcolor[rgb]{1.000,1.000,1.000}$20.6$ \\
        Recursive & \cellcolor[rgb]{0.933,0.960,1.000}$1.61_{\pm 0.02}$ & \cellcolor[rgb]{0.900,0.940,1.000}$12.0_{\pm 0.7}$ & \cellcolor[rgb]{0.900,0.940,1.000}$11.3_{\pm 0.3}$ \\
        Full & \cellcolor[rgb]{0.867,0.920,1.000}$\mathbf{1.37}_{\pm 0.00}$ & \cellcolor[rgb]{0.800,0.880,1.000}$\mathbf{3.05}_{\pm 0.07}$ & \cellcolor[rgb]{0.800,0.880,1.000}$\mathbf{5.85}_{\pm 0.34}$ \\
        Analytic & \cellcolor[rgb]{0.800,0.880,1.000}$1.36$ &  &  \\
        \bottomrule
        \end{tabular}
        \caption{RESS and standard deviation of the estimator $\hat \ell(y)$ for recursive and full training approaches. Values are averaged over 100 observation realizations. Standard deviations are then computed over 5 training attempts (seeds). The standard deviations are estimated using the standard bootstrap approach as explained in  Table~\ref{tab:scale_nonlinearity_ess}. The analytical control does not attain 1 because of time discretization.}\label{tab:scaling_observations_ess}
    \end{table}
    
\begin{figure}[t]
        \centering
        \input{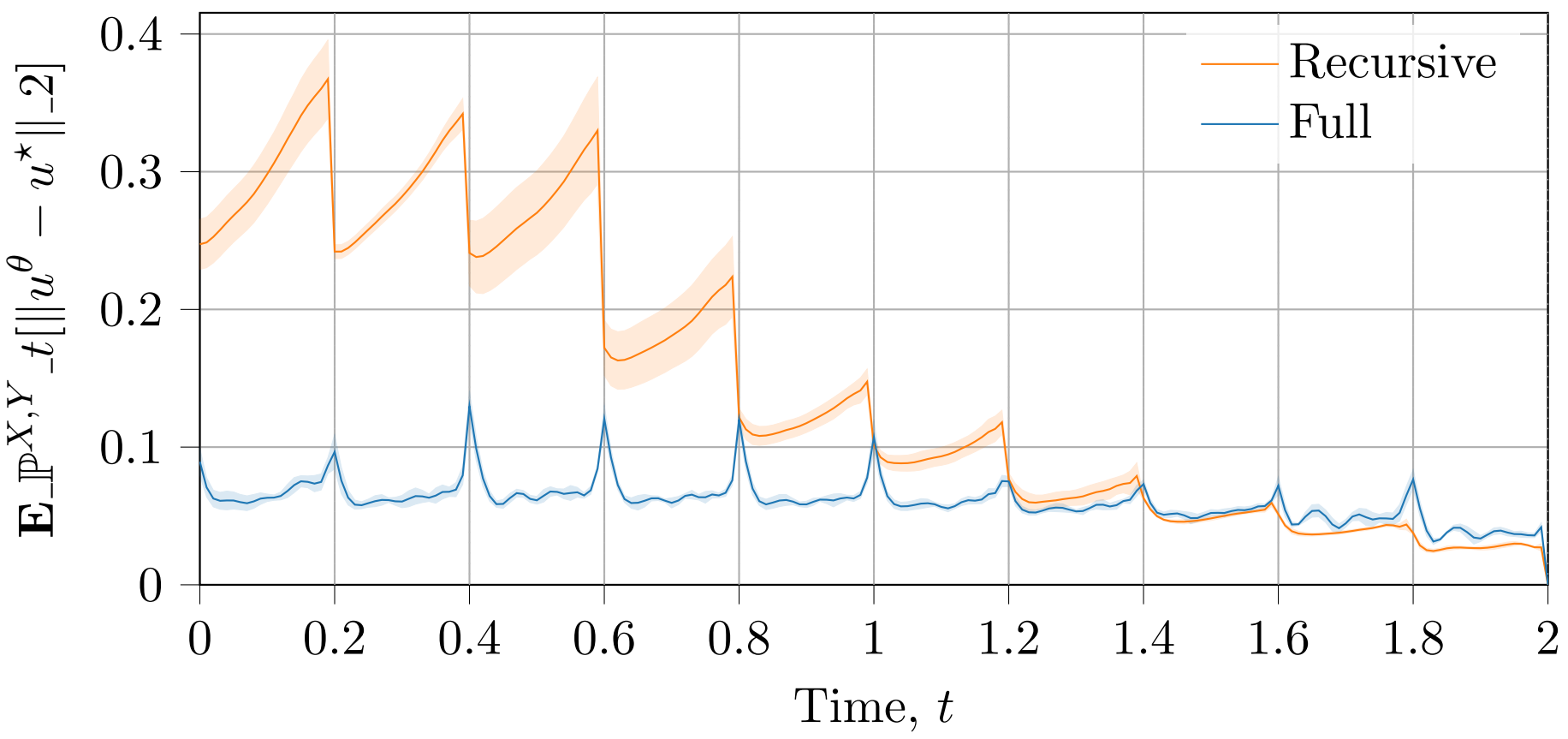}
        \caption{Comparison of the expected controller error between the recursive and full training approaches in the linear spring model, for which the optimal controller is tractable. Here $\mathbb P_t^{X,Y}$ denotes the joint law of $(X_t,Y)$ under the model. The expectation is approximated with $4096$ jointly simulated $(X,Y)$-pairs.}
        \label{fig:l2_error}
    \end{figure}

    To investigate why the recursive approach performs worse, we compare the learned controllers with the analytical optimal controller in the linear-Gaussian spring-mass system. The results are shown in Figure~\ref{fig:l2_error}. Although the recursive training approach has a slightly smaller error towards the terminal time, i.e., the start of the recursion, the error grows at each subsequent recursion step, whereas the full approach maintains a consistently low error.

    \noindent We attribute the performance gap between the methods to a form of \enquote{approximation stacking}: each recursion relies on the accuracy of the previously trained value network $V_i^{\theta,y}$, and if that network is misspecified, the resulting interval controller and the next value network will propagate and possibly amplify this error. There are several reasons why $V_i^{\theta,y}$ might become biased. First, the network may have insufficient capacity to accurately represent the value function. We use the same network architecture as for the controller, and although increasing its capacity may reduce this source of error, it cannot eliminate it. Second, the optimization procedure may fail to converge to the global minimum. While the training curves in Appendix~\ref{sec:loss_curves} show that the losses stabilize during training, this does not rule out local minima. Another source of error is that the loss used to train the value network is itself biased. As discussed in Remark~\ref{rem:biased_target}, this bias decreases with the number of samples used to construct the target. In Appendix~\ref{sec:B_ablation}, we vary this number and find that increasing it has little effect on the performance of the recursive method, suggesting that bias in the loss function is not the primary source of the observed performance gap. Regardless of the precise source, any approximation error in the learned value function is propagated through subsequent stages of the recursion. This accumulation of approximation error is an undesirable structural feature of the recursive approach.
\FloatBarrier

\section{Application to Twisted Particle Filtering}\label{sec:twisting}
    Finally, we consider the long observation sequence regime, where smoothing over the full time horizon becomes increasingly challenging, and apply the learned proposals and value functions within a twisted particle filter. The twisted particle filter is a variation of the particle filter which introduces so-called \textit{twisting potentials} that modify the intermediate target distribution while preserving the overall smoothing target. Well-chosen twisting potentials and corresponding optimal proposals can completely eliminate weight variance, making approximations of these attractive for low-variance likelihood estimation. We keep the notation light here and refer to~\citet{delmoral2004feynmankac, chopin2020introductionsmc} for a full Feynman--Kac treatment. For notational simplicity, we use the same symbols for measures on the underlying probability space and their induced state-path laws. We assume that the conditional prior path laws are absolutely continuous with respect to the proposal path laws, and identify their Radon--Nikodym derivatives, evaluated along a proposal trajectory, with the Girsanov representation used above. \footnote{This identification can sometimes be made explicit. For example, if $\sigma$ is invertible, $W$ can be recovered from $X$ as $W_t = \int_0^t \sigma^{-1}\bigl(\dd X_s - f(X_s)\dd s\bigr).$ In the particle-filter experiment below, $\sigma=\mathrm I_d$, so this identification holds.}

    Let $\mathbb P_i(\d x_i\mid x_{i-1}^+)$ denote the prior law of the path segment on $(t_{i-1},t_i]$ conditional on the state $x_{i-1}^+$ at its start, and let $\mathbb M_i^y(\d x_i\mid x_{i-1}^+)$ denote the corresponding proposal law conditional on $x_{i-1}^+$ and $y$. Given positive twisting potentials $\varphi_i^y$ with $\varphi_0^y\equiv\varphi_N^y\equiv 1$, the smoothing measure can be written as the factorization     \begin{align}\label{eqn:twisted_weight}
        \mathbb P^{\star,y}(\d x) &= \frac{1}{L(y)} \left[\prod_{i=1}^NG_i^y(x_{i}, x_{i-1}^+)\mathbb M_i^y(\d x_i\mid x_{i-1}^+)\right]\delta_{x_0}(\d x_0),\\
        G_i^y(x_i,x_{i-1}^+)
        &=
        g_i(y_i\mid x_i^+)
        \frac{\d \mathbb P_i(\cdot\mid x_{i-1}^+)}{\d \mathbb M_i^y(\cdot\mid x_{i-1}^+)}(x_i)
        \frac{\varphi_i^y(x_i^+)}{\varphi_{i-1}^y(x_{i-1}^+)},
    \end{align}
    where the product of the $\mathbb M_i^y$ factors is the proposal measure and the product of the $G_i^y$ factors is a correction factor that ensures that the expression equals the smoothing measure. The Radon--Nikodym derivative compensates for replacing the prior with the proposal, and the ratio involving $\varphi_i^y$ telescopes and amounts to multiplication by 1. The \enquote{optimal} choices of $\mathbb M_i^y$ and $\varphi_i^y$ are given by the next proposition.
    \begin{proposition}[Optimal Twisting]\label{prop:opt_twisting}
        The optimal choice of twisting potentials and proposals in the sense of giving a state-independent weight update is given by
        \begin{align}
            \varphi_i^y(x_i^+) &= h_{i+1}^y(t_i,x_i^+) = \exp(-V_{i+1}^{\star,y}(x_i^+)),
            && i=1,\dots,N-1,\\
            \varphi_0^y&\equiv\varphi_N^y\equiv1,\\
            \mathbb M_i^y(\d x_i\mid x_{i-1}^+) &= \mathbb P_i(\d x_i\mid x_{i-1}^+, Y_{i:N} = y_{i:N}),
            && i=1,\dots,N.
        \end{align}
    \end{proposition}
    The proof is given in Appendix~\ref{sec:proof_optimal_twisting}. Intuitively, twisting is a way to incorporate likelihood information from future observations into the current proposal segment, rather than propagating using only local information and correcting afterward. The connection between twisting, change of measure and Doob's $h$-transform is explored in \citet{continuous_time_twisting}.
    
    The factorization in~\eqref{eqn:twisted_weight} corresponds naturally to a sequential Monte Carlo algorithm to estimate the observation likelihood $L(y)$, which is shown in Algorithm~\ref{alg:generic_pf}. Notice that in the particle filter the choice of twisting potentials becomes relevant despite their telescoping property since they determine the intermediate target distributions for the resampling operation.
    \begin{algorithm}[H]
    \caption{Twisted particle filter}\label{alg:generic_pf}
    \begin{algorithmic}[1]
    \Require Number of particles $M$, observation sequence $y$
    \State $x_0^j \sim \delta_{x_0}(\cdot)$\Comment{Initialize particles}
    \State $w_0^j \gets 1/M$\Comment{Initialize weights}
    \State $\widehat L_M^{\mathrm{PF}}(y) \gets 1$\Comment{Initialize likelihood estimator}
    \For{$i=1,2,\dots,N$}
        \State $r(j)\gets$ \texttt{resample\_indices}($w_{i-1}^{1:M}$)\Comment{e.g., systematic resampling}
        \State $x_i^j\sim \mathbb M_i^y(\cdot\mid (x_{i-1}^{r(j)})^+)$\Comment{Propose trajectory extensions}
        \State $\tilde w_i^j \gets G_i^y(x_i^j,(x_{i-1}^{r(j)})^+)$\Comment{Correct with weights}
        \State $\widehat L_M^{\mathrm{PF}}(y) \gets \widehat L_M^{\mathrm{PF}}(y)\, M^{-1}\sum_{k=1}^M\tilde w_i^k$\Comment{Update likelihood estimator}
        \State $w_i^j\gets \tilde w_i^j/\sum_{k=1}^M\tilde w_i^k$  \Comment{Normalize weights}
    \EndFor
    \State \Return $\widehat L_M^{\mathrm{PF}}(y)$
    \end{algorithmic}
    \end{algorithm}

    \noindent Importantly, the optimal twisting construction involves the same objects that are approximated in the neural-network training paradigms above: a value function summarizing the likelihood of future observations, and a proposal law conditioned on all future observations. Let $\mathbb P_i^{\theta,y}$ denote the interval law induced by $u_i^{\theta,y}$. Application of our method to twisting is thus direct: for $i=1,\dots,N-1$, we use $\varphi_i^y = \exp(-V_{i+1}^{\theta,y})$, and for $i=1,\dots,N$, we use $\mathbb M_i^y = \mathbb P_i^{\theta,y}$ to approximate the optimally twisted particle filter.

\subsection{Experiment}

\begin{figure}
        \centering
        \includegraphics[width=0.7\linewidth]{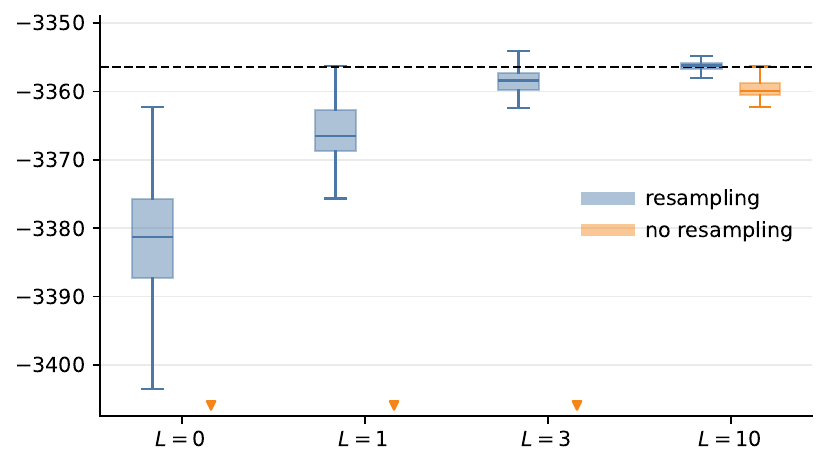}
        \caption{Variability of the estimated log-likelihood with different lookahead lengths $L$, with and without systematic resampling. The dashed line is the true log-likelihood computed by the Kalman filter. Estimates are based on 100 runs of the particle filters with 100 particles each.}
        \label{fig:twisting_logz}
    \end{figure}

    We evaluate the twisted particle filter on a four-dimensional linear spring-mass model with 1000 observations separated by 0.2 time units and $\sigma_y = 1$. The controller is trained with a maximum of 10 future observations with the $\wlogvar$ loss and the full training approach. The steady-state distribution of the SSM is tractable and is used to initialize training on states representative of the steady-state regime. Since full training does not require value networks for the controller, these are trained recursively after the controller has been trained. The trained proposal is then applied in a rolling-window fashion with varying lookahead (number of future observations known at any time). The results are shown in Figure~\ref{fig:twisting_logz}.
    The results show that the twisted particle filter using the trained proposal substantially improves the log-likelihood estimate. With the 100 particles used in this experiment, the bootstrap method ($L=0$) and the twisted particle filter with lookahead 1 (corresponding to the FA-APF filter) exhibit substantial bias. However, with longer lookahead both bias and variance of the estimator are reduced, indicating that the learned networks are able to successfully incorporate information about observations several steps into the future.
\FloatBarrier
\section{Conclusion}\label{sec:conclusion}
    We have studied neural approximations of Doob's $h$-transform as low-variance proposals for importance sampling in a smoothing context. Our experiments reveal a trade-off between mode coverage and weight variance: proposal-side objectives can achieve low variance while risking mode collapse, whereas posterior-side objectives better cover the target but tend to produce higher-variance estimators. We therefore introduce a weighted log-variance loss that balances these two behaviors and performs consistently well across our benchmarks. In the multiple-observation setting, we find that joint training is preferable to exploiting the recursive structure of Doob's transform, as approximation errors in the latter accumulate across observation intervals. Finally, we demonstrate the applicability of learned multi-observation controls and value functions to twisted particle filtering, where they can reduce the variance of log-likelihood estimation over long observation sequences.

    \acks{This work was partially supported by the Wallenberg AI, Autonomous Systems and Software Program (WASP) funded by the Knut and Alice Wallenberg Foundation. Computational resources were provided by the National Academic Infrastructure for Supercomputing in Sweden (NAISS), funded by the Swedish Research Council. We also thank Christian A. Naesseth for insightful discussions about self-normalization for the cross entropy loss.

    \textit{AI statement:} The initial manuscript and numerical experiments were developed without generative AI tools. As these tools evolved during the project, they were incorporated as part of the workflow for subsequent revisions. In particular, the exponential-arc construction refines an idea suggested by an LLM, and the proof in Appendix~\ref{sec:doob_regularity_conditions} was initially generated in full through interactions with an LLM. We also used generative AI for localized edits and to check derivations. In the numerical code, AI tools assisted with implementing some SDE and observation models, checking consistency, refactoring and scripting. All AI-generated material has been reviewed by the authors.}

\appendix
\section{Proofs and Derivations}
    This appendix contains the proofs and derivations for the main text.
\subsection{Proof of Lemma~\ref{lem:recursion_lemma}}\label{sec:recursion_lemma_proof}
   Fix $i\in\{1,\dots, N\}$, $y\in \mathsf Y$, $t\in[t_{i-1},t_i]$, and $x\in\mathbb R^d$, and write $X_s=X_s^{t,x}$ for $s\geq t$. By the tower property,
    \begin{align}
        h_i^y(t,x)
        &= \ev_{\mathbb P}\left[\ev_{\mathbb P}\left[g_i(y_i\mid X_{t_i})\prod_{j=i+1}^Ng_j(y_j\mid X_{t_j})\,\middle|\, \mathcal F_{t_i}\right]\right]\\
        &= \ev_{\mathbb P}\left[g_i(y_i\mid X_{t_i})h_{i+1}^y(t_i,X_{t_i})\right],
    \end{align}
    where the second equality follows by pulling out the $\mathcal F_{t_i}$-measurable factor $g_i(y_i\mid X_{t_i})$ and applying the Markov property.
    The observation time relations are immediate from the special case $t = t_i$.\hfill\(\blacksquare\)

\subsection{Sufficient Conditions for Assumption~\ref{ass:doob-regularity}}
\label{sec:doob_regularity_conditions}
Here we give conditions suited to the models in Section~\ref{sec:experiments}.
We prove regularity by differentiating with respect to the initial state.
Thus we require smooth likelihoods, but do not require nondegenerate noise.
Write $C_{\mathrm b}^2(\mathbb R^d)$ for the twice continuously differentiable functions
whose values and first and second derivatives are bounded. For $t\leq s$,
let $X_s^{t,x}$ denote the solution started from $x$ at time $t$, and write
\[
 (\mathcal A\phi)(x)
 =f(x)^\top\nabla\phi(x)
  +\frac12\operatorname{Tr}\!\left(\sigma\sigma^\top D^2\phi(x)\right).
\]
\begin{proposition}[Sufficient Conditions for Assumption~\ref{ass:doob-regularity}]
\label{prop:doob-regularity-sufficient}
Let $\sigma\in\mathbb R^{d\times d'}$ be a constant. Suppose that
\begin{enumerate}
 \item[(i)] $f\in C^2(\mathbb R^d;\mathbb R^d)$ and
 \[
 \sup_{x\in\mathbb R^d}\lVert D^2f(x)\rVert<\infty;
 \]
 \item[(ii)] for some $C\geq0$,
 \[
 \langle x,f(x)\rangle\leq C(1+\lVert x\rVert^2),
 \qquad x\in\mathbb R^d;
 \]
 \item[(iii)] for every $i$ and every fixed observation value $y_i$, the map
 \[
 x\longmapsto g_i(y_i\mid x)
 \]
 belongs to $C_{\mathrm b}^2(\mathbb R^d)$ and is strictly positive.
\end{enumerate}
Then Assumption~\ref{ass:doob-regularity} holds.
\end{proposition}

\begin{proof}
Fix $y=(y_1,\ldots,y_N)$, write $h_i=h_i^y$, and set
$X_s^x=X_s^{0,x}$. We use operator norms for matrices and bilinear
maps, and write $\lVert\cdot\rVert_F$ for the Frobenius norm.

Since $f$ is locally Lipschitz, the SDE has a unique strong solution
up to its explosion time. For
$R(x)=\sqrt{1+\lVert x\rVert^2}$, the radial growth assumption gives
\[
\mathcal AR(x)
=
\frac{\langle x,f(x)\rangle}{R(x)}
+\frac{\lVert\sigma\rVert_F^2}{2R(x)}
-\frac{\lVert\sigma^\top x\rVert^2}{2R(x)^3}
\leq CR(x)
\]
for a sufficiently large finite constant $C\geq0$. Since $R$ is
coercive, the Lyapunov non-explosion criterion gives a global solution
for every fixed starting point
\citep[Chapter~3]{khasminskii2012stochastic}.

Next we prove an exponential moment bound. Since
$\lVert\sigma^\top\nabla R(x)\rVert\leq\lVert\sigma\rVert$,
It\^o's formula gives
\[
e^{-Cs}R(X_s^x)\leq R(x)+M_s^x,
\qquad
M_s^x=\int_0^s
e^{-Cr}\nabla R(X_r^x)^\top\sigma\,\mathrm dW_r.
\]
For $S>0$, its quadratic variation satisfies
\[
[M^x]_S
=
\int_0^S e^{-2Cr}
\lVert\sigma^\top\nabla R(X_r^x)\rVert^2\,\mathrm dr
\leq\lVert\sigma\rVert^2S.
\]
The exponential martingale inequality therefore gives
\[
\mathbb P\left(\sup_{s\leq S}M_s^x\geq a\right)
\leq\exp\left(-\frac{a^2}{2\lVert\sigma\rVert^2S}\right),
\qquad a>0,
\]
when $\sigma\neq0$, while $M^x\equiv0$ when $\sigma=0$. Since
\[
\sup_{s\leq S}R(X_s^x)
\leq e^{CS}\left(R(x)+\sup_{s\leq S}M_s^x\right),
\]
we obtain, for every compact $\mathcal K\subset\mathbb R^d$, every
finite $S>0$, and every $q>0$,
\begin{equation}
\label{eq:doob-flow-exp-moment}
\sup_{x\in\mathcal K}
\mathbb E\exp\!\left(q\sup_{s\leq S}\lVert X_s^x\rVert\right)
<\infty.
\end{equation}

Because the noise is additive, $Z_s^x=X_s^x-\sigma W_s$ solves
\[
\dot Z_s^x=f(Z_s^x+\sigma W_s),\qquad Z_0^x=x.
\]
Boundedness of $D^2f$ implies that $f$ grows at most quadratically.
Together with (ii) and boundedness of each Brownian path on $[0,S]$,
this gives
\[
\begin{aligned}
\langle z,f(z+\sigma W_s)\rangle
&=\langle z+\sigma W_s,f(z+\sigma W_s)\rangle
  -\langle\sigma W_s,f(z+\sigma W_s)\rangle\\
&\leq C_{W,S}(1+\lVert z\rVert^2),\qquad 0\leq s\leq S,
\end{aligned}
\]
for a finite path-dependent constant $C_{W,S}$. Thus the pathwise ODE
is global for all starting points. Its vector field is continuous in
time with two continuous spatial derivatives, so standard smooth
dependence on initial conditions
\citep[Chapter~5]{hartman2002ordinary} gives jointly continuous
spatial derivatives
\[
J_s^x=D_xX_s^x,\qquad K_s^x=D_x^2X_s^x.
\]
They satisfy the variational equations
\[
\begin{aligned}
\dot J_s^x&=Df(X_s^x)J_s^x,
&J_0^x&=\mathrm I,\\
\dot K_s^x&=Df(X_s^x)\circ K_s^x
           +D^2f(X_s^x)\circ(J_s^x,J_s^x),
&K_0^x&=0,
\end{aligned}
\]
where $D^2f(X_s^x)\circ(J_s^x,J_s^x)$ denotes the bilinear map
$(v,w)\mapsto D^2f(X_s^x)[J_s^xv,J_s^xw]$.

Choose $L\geq0$ such that
$\lVert Df(z)\rVert\leq L(1+\lVert z\rVert)$ and
$\lVert D^2f(z)\rVert\leq L$ for all $z$, and write
\[
B_s^x=\int_0^s\lVert Df(X_r^x)\rVert\,\mathrm dr.
\]
Gronwall's inequality gives $\lVert J_s^x\rVert\leq e^{B_s^x}$,
and variation of constants yields
\[
\begin{aligned}
\lVert K_s^x\rVert
&\leq L\int_0^s e^{B_s^x-B_r^x}\lVert J_r^x\rVert^2\,\mathrm dr
\leq L e^{B_s^x}\int_0^s e^{B_r^x}\,\mathrm dr
\leq Ls e^{2B_s^x}.
\end{aligned}
\]
Since
\[
B_S^x\leq LS\left(1+\sup_{s\leq S}\lVert X_s^x\rVert\right),
\]
\eqref{eq:doob-flow-exp-moment} shows that
$\sup_{s\leq S}\lVert J_s^x\rVert$ and
$\sup_{s\leq S}\lVert K_s^x\rVert$ have moments of every finite
positive order, locally uniformly in $x$.

For $t\in[t_{i-1},t_i]$, time homogeneity gives
\[
h_i(t,x)=\mathbb E[F_i(t,x)],
\qquad
F_i(t,x)=\prod_{j=i}^N g_j\bigl(y_j\mid X_{t_j-t}^x\bigr).
\]
The likelihood factors are bounded and strictly positive, so $h_i$
is bounded and strictly positive. Pathwise continuity and bounded
convergence give joint continuity on the closed strip.

The product and chain rules give
\[
\begin{aligned}
\lVert D_xF_i(t,x)\rVert
&\leq C_y\sup_{s\leq S}\lVert J_s^x\rVert,\\
\lVert D_x^2F_i(t,x)\rVert
&\leq C_y\left(
\sup_{s\leq S}\lVert K_s^x\rVert
+\left(\sup_{s\leq S}\lVert J_s^x\rVert\right)^2
\right),
\end{aligned}
\]
where $S=t_N-t_{i-1}$ and $C_y<\infty$ depends only on the fixed
likelihood functions and their first two spatial derivatives.
These estimates give locally uniform $L^p$ bounds for every $p>1$,
uniformly in $t$ on the closed strip. Writing increments along line
segments therefore justifies differentiation under the expectation;
uniform integrability and pathwise joint continuity justify passage
to limits in $(t,x)$. Consequently,
\[
D_x^k h_i(t,x)=\mathbb E[D_x^kF_i(t,x)],\qquad k=1,2,
\]
and both derivatives are jointly continuous on the closed strip.

We now obtain the time derivative from the Markov property.
Fix $t\in(t_{i-1},t_i)$ and $x\in\mathbb R^d$, and set
$q_\delta(z)=h_i(t+\delta,z)$ for $0<\delta<t_i-t$.
Then $h_i(t,x)=\mathbb E[q_\delta(X_\delta^x)]$, so
\[
\frac{h_i(t+\delta,x)-h_i(t,x)}{\delta}
=-\frac1\delta\mathbb E\left[
q_\delta(X_\delta^x)-q_\delta(x)\right].
\]
Let $\tau=\inf\{s\geq0:\lVert X_s^x-x\rVert\geq1\}$.
Dynkin's formula \citep[Section~7.4]{oksendal2003stochastic},
applied after multiplying $q_\delta$ by a smooth cutoff equal to one
near the closed unit ball around $x$, gives
\[
\mathbb E\left[q_\delta(X_{\delta\wedge\tau}^x)-q_\delta(x)\right]
=
\mathbb E\int_0^{\delta\wedge\tau}
\mathcal A q_\delta(X_s^x)\,\mathrm ds.
\]
Since $f$ is bounded on this ball, for sufficiently small $\delta$,
$\{\tau\leq\delta\}$ requires
$\sup_{s\leq\delta}\lVert\sigma W_s\rVert\geq1/2$.
The fourth-moment maximal inequality for Brownian motion thus gives
$\mathbb P(\tau\leq\delta)=O(\delta^2)$.
Since $q_\delta$ is uniformly bounded, replacing $X_\delta^x$ by
$X_{\delta\wedge\tau}^x$ changes the expected terminal value by
$o(\delta)$. Hence
\[
\begin{aligned}
\frac{h_i(t+\delta,x)-h_i(t,x)}{\delta}
&=-\frac1\delta\mathbb E\int_0^{\delta\wedge\tau}
\mathcal A h_i(t+\delta,X_s^x)\,\mathrm ds+o(1)
\longrightarrow-\mathcal A h_i(t,x).
\end{aligned}
\]
Here the integrands are uniformly bounded on the stopped region,
and the limit follows from joint continuity of the spatial
derivatives and $X_s^x\to x$ as $s\downarrow0$.
Using $h_i(t-\delta,x)=\mathbb E[h_i(t,X_\delta^x)]$ gives the same
limit from the left. Thus $\partial_t h_i=-\mathcal A h_i$ is jointly
continuous on the open strip, and
\[
h_i\in C([t_{i-1},t_i]\times\mathbb R^d)
\cap C^{1,2}((t_{i-1},t_i)\times\mathbb R^d).
\]
At $t=t_i$, the defining expectation also gives
\begin{align}
    h_i(t_i,x)=g_i(y_i\mid x)h_{i+1}(t_i,x),
\qquad h_{N+1}\equiv1.
\end{align}
Since $y$ was arbitrary, Assumption~\ref{ass:doob-regularity} holds.
\end{proof}

\begin{remark}
\label{rem:experimental-models-doob-regularity}
All drift coefficients in Section~\ref{sec:experiments} are polynomials of
degree at most two, so their second derivatives are bounded. The radial
bound in (ii) can be checked directly. For the spring--mass model,
$f(x)=Ax$ and
$\langle x,f(x)\rangle=x^\top(A+A^\top)x/2\leq C\lVert x\rVert^2$.
For Lorenz--63, cancellation of the cubic terms gives
\[
 \langle x,f(x)\rangle
 =-\alpha x_1^2-x_2^2-\beta x_3^2+(\alpha+\rho)x_1x_2
 \leq C\lVert x\rVert^2.
\]
For Lorenz--96, cyclic indexing gives
\[
 \sum_{i=1}^d x_i(x_{i+1}-x_{i-2})x_{i-1}=0,
 \qquad
 \langle x,f(x)\rangle
 =-\lVert x\rVert^2+F\sum_{i=1}^d x_i
 \leq-\tfrac12\lVert x\rVert^2+\tfrac12dF^2.
\]
For the von Mises example, $f(x)=x$, so
$\langle x,f(x)\rangle=x^2$.

For every fixed observation, the Gaussian likelihoods
$g_i(y_i\mid x)=\mathcal N(y_i\mid Hx,R)$, with $R$ positive definite,
are strictly positive and belong to $C_{\mathrm b}^2$, regardless of the rank of
$H$. Their derivatives are polynomials in $R^{-1/2}(y_i-Hx)$ times the
same Gaussian factor, and hence are bounded.
The von Mises likelihood is smooth and periodic in $x$, so it too is
strictly positive and belongs to $C_{\mathrm b}^2$.
Thus the proposition applies to every model in the experiments.

\end{remark}
      
\subsection{Proof of Proposition~\ref{thm:doob}}\label{sec:doob_proof}

    For $k=1,\ldots,N$ set
    \begin{align}
    A^y_k
    :=
    \prod_{j=1}^{k-1} g_j(y_j\mid X_{t_j})
    \end{align}
    with $A_1^y = 1$. Let $A^y= A_{N+1}^y$
    and consider the density process of $\mathbb P^{\star,y}$ with respect to
    $\mathbb P$,
    \begin{align}
    M_t^y
    :=
    \ev_{\mathbb P}
    \left[
    \frac{A^y}{L(y)}
    \middle|
    \mathcal F_t
    \right].
    \end{align}
    By~\eqref{eqn:posterior_kernel}, $M^y$ is a uniformly integrable martingale
    with
    \begin{align}
    M_0^y=1,
    \qquad
    M_T^y
    =
    \frac{A^y}{L(y)}
    =
    \frac{\dd\mathbb P^{\star,y}}{\dd\mathbb P}.
    \end{align}
    If $t\in(t_{i-1},t_i)$, then $A_i^y$ is $\mathcal F_t$-measurable, and the
    Markov property gives
    \begin{equation}
    M_t^y
    =
    \frac{A_i^y}{L(y)}
    \ev_{\mathbb P}
    \left[
    \prod_{j=i}^N
    g_j(y_j\mid X_{t_j})
    \middle|
    \mathcal F_t
    \right]
    =
    \frac{A_i^y}{L(y)}
    h_i^y(t,X_t).
    \label{eqn:density-h-representation}
    \end{equation}
    At an observation time $t_i$, Lemma~\ref{lem:recursion_lemma} gives
    \begin{equation*}
        A_i^y h_i^y(t_i,X_{t_i})
    =
    A_i^y
    g_i(y_i\mid X_{t_i})
    h_{i+1}^y(t_i,X_{t_i})\
    =
    A_{i+1}^y
    h_{i+1}^y(t_i,X_{t_i}).
    \end{equation*}
    Hence the intervalwise expressions in~\eqref{eqn:density-h-representation}
    match at the observation times, and $M^y$ has a continuous version.
    Since $A_i^y>0$ almost surely and $h_i^y>0$ everywhere, this version
    is strictly positive at every time almost surely.
    
    Fix now $i$ and work on $(t_{i-1},t_i)$. Applying It\^o's formula to
    \eqref{eqn:density-h-representation} yields
    \begin{align}
    \dd M_t^y
    &=
    \frac{A_i^y}{L(y)}
    (\partial_t+\mathcal A)h_i^y(t,X_t)\dd t
    +
    \frac{A_i^y}{L(y)}
    \nabla h_i^y(t,X_t)^\top\sigma\dd W_t.
    \end{align}
    The left-hand side is a martingale differential. By uniqueness of the
    continuous semimartingale decomposition, its finite-variation part therefore
    vanishes. Thus
    \begin{equation}
    \dd M_t^y
    =
    \frac{A_i^y}{L(y)}
    \nabla h_i^y(t,X_t)^\top\sigma\dd W_t\
    =
    M_t^y
    \bigl(u_i^{\star,y}(t,X_t)\bigr)^\top
    \dd W_t.
    \label{eqn:density-martingale-doob}
    \end{equation}
    These identities extend across the observation times. Indeed, on each
    open interval, the quadratic variation of $M^y$ gives
    \[
    \int (M_t^y)^2\lVert u^{\star,y}(t,X_t)\rVert^2\dd t
    = \int \dd\langle M^y\rangle_t.
    \]
    The right-hand side is finite over $[0,T]$ almost surely, and the
    continuous, strictly positive process $M^y$ is bounded away from zero
    on $[0,T]$ almost surely. Hence
    $\int_0^T\lVert u^{\star,y}(t,X_t)\rVert^2\dd t<\infty$ almost surely.
    The covariation $\langle W,M^y\rangle$ is continuous, so it has no
    atoms at the finitely many observation times. Consequently,
    \begin{align}
    \dd\langle W,M^y\rangle_t
    =
    M_t^y
    u^{\star,y}(t,X_t)\dd t,
    \end{align}
    where the finitely many observation times are immaterial.
    
    Girsanov's theorem in density-process form now shows that
    \begin{align}
    \Bigg(W_t
    -
    \int_0^t
    \frac{1}{M_s^y},
    \dd\langle W,M^y\rangle_s
    \Bigg)_{t\in[0,T]}
    \end{align}
    is a $\mathbb P^{\star,y}$-local martingale. By the preceding identity this
    process is precisely
    \begin{align}
    W_t^{\star,y}
    =
    W_t
    -
    \int_0^t
    u^{\star,y}(s,X_s)\dd s.
    \end{align}
    Its quadratic covariation is unchanged by the finite-variation term, so
    \begin{align}
    \langle W^{\star,y,k},W^{\star,y,\ell}\rangle_t
    =
    \delta_{k\ell}t.
    \end{align}
    L'evy's characterization therefore implies that $W^{\star,y}$ is a
    Brownian motion under $\mathbb P^{\star,y}$. Substitution of
    \begin{align}
    \dd W_t
    =
    \dd W_t^{\star,y}
    +
    u^{\star,y}(t,X_t)\dd t
    \end{align}
    into the prior SDE gives the claimed posterior dynamics.\hfill\(\blacksquare\)

\subsection{Proof of Proposition~\ref{prop:importance_sampling}}\label{sec:proof_importance_sampling}
        Let $\mu$ be a probability measure on $(\Omega, \mathcal F)$. Let $g\colon\Omega\to(0,\infty)$ be $\mu$-integrable and assume that $0 < \int_\Omega g(\omega)\dd \mu(\omega) < \infty$. Define the normalizing constant
        \begin{align}
            \alpha := \int_\Omega g(\omega)\dd \mu(\omega).
        \end{align}
        Define the normalized target measure
        \begin{align}
            \eta(A) := \int_A\frac{g(\omega)}{\alpha}\dd \mu(\omega),\quad A \in \mathcal F.
        \end{align}
        Let $\nu$ be another probability measure on $(\Omega, \mathcal F)$ such that $\nu\sim\mu$ and define the random variable
        \begin{align}
            \tilde w(\omega) = g(\omega)\frac{\d \mu}{\d \nu}(\omega).
        \end{align}
        We now wish to prove that $\ev_{\nu}[\tilde w(\omega)] = \alpha$, i.e., $\tilde w(\omega)$ is an unbiased estimator of $\alpha$ under $\nu$. This is immediate since
        \begin{align}
            \ev_{\nu}[\tilde w(\omega)] = \int_\Omega g(\omega)\frac{\d \mu}{\d \nu}(\omega)\dd \nu(\omega) = \int_\Omega g(\omega)\dd \mu(\omega) = \alpha
        \end{align}
        by change of measure. In the special case that the proposal measure is the target measure, i.e., $\nu = \eta$, we have $\eta\sim\mu$ by strict positivity of $g$. Since $\frac{\d \eta}{\d \mu}(\omega)=\frac{g(\omega)}{\alpha}$, the reciprocal relation gives $\frac{\d \mu}{\d \eta}(\omega) = \frac{\alpha}{g(\omega)}$ and we have
        \begin{align}
            \tilde w(\omega) = g(\omega)\frac{\d \mu}{\d \eta}(\omega) = g(\omega)\frac{\alpha}{g(\omega)} = \alpha
        \end{align}
        $\nu$-a.s., making $\tilde w$ constant with zero variance under the proposal measure when $\nu=\eta$.

        To prove the second statement, let $\varphi$ be a bounded measurable test function. Let $(\omega^m)_{m\geq 1}$ be $\nu$-IID draws from $\Omega$, let $w^m:=\tilde w(\omega^m)/\sum_{j=1}^M\tilde w(\omega^j)$, and consider
        \begin{align}
            \sum_{m=1}^M \varphi(\omega^m) w^m = \frac{\frac1M\sum_{m=1}^M \varphi(\omega^m)\tilde w(\omega^m)}{\frac1M \sum_{m=1}^M \tilde w(\omega^m)}.
        \end{align}
        By the strong law of large numbers, since $\varphi$ is bounded and $\tilde w\in L^1(\nu)$,
        \begin{align}
            \frac1M\sum_{m=1}^M \varphi(\omega^m)\tilde w(\omega^m) \to \ev_{\nu}[\varphi(\omega)\tilde w(\omega)]
        \end{align}
        a.s. as $M\to\infty$. Similarly, since $\ev_{\nu}[\tilde w]=\alpha<\infty$,
        \begin{align}
            \frac1M \sum_{m=1}^M \tilde w(\omega^m) \to \ev_{\nu}[\tilde w(\omega)] = \alpha
        \end{align}
        a.s. as $M\to\infty$. Using this, we get as $M\to\infty$, a.s., that
        \begin{align}
            \frac{\frac1M\sum_{m=1}^M \varphi(\omega^m)\tilde w(\omega^m)}{\frac1M \sum_{m=1}^M \tilde w(\omega^m)} &\to \frac{1}{\alpha}\int_\Omega \varphi(\omega)g(\omega)\frac{\d \mu}{\d \nu}(\omega)\dd \nu(\omega) \\
            &= \frac{1}{\alpha}\int_\Omega \varphi(\omega)g(\omega)\dd \mu(\omega) \\
            &= \int_\Omega \varphi(\omega)\dd \eta(\omega) \\
            &= \ev_{\eta}[\varphi(\omega)].
        \end{align}
        The proposition follows by identifying $\mu=\mathbb P$, $\nu=\mathbb P^{u,y}$, $g(\omega)=\prod_j g_j(y_j\mid X_{t_j}(\omega))$, $\eta=\mathbb P^{\star,y}$, $\alpha=L(y)$ and taking  the test function to be $\varphi\circ X$, with $\varphi\in C_{\mathrm b}(\mathsf X)$.
\subsection{Proof of Corollary~\ref{cor:doob-admissibility}}\label{sec:doob-admissibility_proof}
    The proof of Proposition~\ref{thm:doob} establishes that
    $\int_0^T\lVert u^{\star,y}(t,X_t)\rVert^2\dd t<\infty$
    almost surely. The intervalwise stochastic differential
    \eqref{eqn:density-martingale-doob}, extended across the observation
    times by continuity, together with $M_0^y=1$, identifies
    $M^y$ with the stochastic exponential
    \[
    M_t^y=\exp\left(
    \int_0^t u^{\star,y}(s,X_s)^\top\dd W_s
    -\frac12\int_0^t\lVert u^{\star,y}(s,X_s)\rVert^2\dd s
    \right)=Z_t^{u^{\star,y},y}.
    \]
    This exponential is a true martingale because $M^y$ is uniformly
    integrable. Both conditions defining $\mathcal U$ therefore hold.\hfill\(\blacksquare\)

\subsection{Proof of Proposition~\ref{prop:profile_characterization}}\label{sec:profile_characterization_proof}
    For the endpoint $\lambda=0$, we have
    \begin{align}
        K_u(0)
        =
        \log \ev_{\mathbb P^u}\!\left[e^{0\ell_u}\right]
        =
        \log 1
        =
        0.
    \end{align}
    Similarly, for $\lambda=1$,
    \begin{align}
        K_u(1)
        &=
        \log \ev_{\mathbb P^u}\!\left[e^{\ell_u}\right]
        =
        \log \int
        \frac{\d \mathbb P^\star}{\d \mathbb P^u}
        \,\d \mathbb P^u
        =
        \log 1
        =
        0.
    \end{align}
    For any $\lambda\in(0,1)$,
    \begin{align}
        K_u(\lambda)
        &=
        \log \ev_{\mathbb P^u}\!\left[
            \left(e^{\ell_u}\right)^\lambda
        \right]
        \le
        \log \left(
            \ev_{\mathbb P^u}\!\left[e^{\ell_u}\right]
        \right)^\lambda
        =
        \lambda\log 1
        =
        0,
    \end{align}
    where the inequality follows from Jensen's inequality, since
    $x\mapsto x^\lambda$ is concave for $\lambda\in(0,1)$. Finally, equivalence of $\mathbb P^\star$ and $\mathbb P^u$ implies
    \begin{align}
        \frac{\d \mathbb P^\star}{\d \mathbb P^u}
        >0
        \qquad
        \mathbb P^u\text{-a.s.}
    \end{align}
    Hence, for every $\lambda\in[0,1]$,
    \begin{align}
        \left(
            \frac{\d \mathbb P^\star}{\d \mathbb P^u}
        \right)^\lambda
        >0
        \qquad
        \mathbb P^u\text{-a.s.},
    \end{align}
    and therefore
    \begin{align}
        \ev_{\mathbb P^u}\!\left[e^{\lambda\ell_u}\right]>0.
    \end{align}
    Together with the upper bound above, this shows
    \begin{align}
        -\infty<K_u(\lambda)\le0,
        \qquad \lambda\in[0,1].
    \end{align}

    To show the strict convexity property, take $\lambda_0\neq\lambda_1\in[0,1]$ and $t\in(0,1)$. Then
    \begin{align}
        K_u((1-t)\lambda_0+t\lambda_1)
        &=
        \log \ev_{\mathbb P^u}\!\left[
            e^{(1-t)\lambda_0\ell_u}
            e^{t\lambda_1\ell_u}
        \right] \\
        &\le
        \log \left(
            \ev_{\mathbb P^u}\!\left[e^{\lambda_0\ell_u}\right]
        \right)^{1-t}
        \left(
            \ev_{\mathbb P^u}\!\left[e^{\lambda_1\ell_u}\right]
        \right)^t \\
        &=
        (1-t)K_u(\lambda_0)
        +
        tK_u(\lambda_1),
    \end{align}
    where the inequality follows from Hölder's inequality with
    $p=1/(1-t)$ and $q=1/t$. This shows that $K_u$ is convex.

    Equality in Hölder's inequality holds if and only if
    \begin{align}
        e^{\lambda_0\ell_u}
        =
        c\,e^{\lambda_1\ell_u}
        \qquad
        \mathbb P^u\text{-a.s.}
    \end{align}
    for some constant $c>0$. Since $\lambda_0\neq\lambda_1$, this requires
    \begin{align}
        \ell_u
        =
        \frac{\log c}{\lambda_0-\lambda_1}
        \qquad
        \mathbb P^u\text{-a.s.},
    \end{align}
    and hence $\ell_u$ is constant $\mathbb P^u$-a.s. But if $\ell_u$ is constant, then
    \begin{align}
        1
        =
        \ev_{\mathbb P^u}\!\left[e^{\ell_u}\right]
    \end{align}
    implies that this constant must be zero. Therefore
    \begin{align}
        \ell_u=0
        \qquad
        \mathbb P^u\text{-a.s.},
    \end{align}
    which is equivalent to
    \begin{align}
        \frac{\d\mathbb P^\star}{\d\mathbb P^u}
        =
        1
        \qquad
        \mathbb P^u\text{-a.s.},
    \end{align}
    and thus $\mathbb P^\star=\mathbb P^u$.

    Thus, if $\mathbb P^\star\neq\mathbb P^u$, equality in the convexity
    inequality cannot occur for $\lambda_0\neq\lambda_1$ and $t\in(0,1)$,
    so $K_u$ is strictly convex. Conversely, if
    $\mathbb P^\star=\mathbb P^u$, then $\ell_u=0$ $\mathbb P^u$-a.s.,
    and therefore $K_u\equiv0$, which is not strictly convex.

    Finally, to show the first and second derivative relations, define
    \begin{align}
        Z_u(\lambda)
        :=
        \ev_{\mathbb P^u}\!\left[e^{\lambda\ell_u}\right],
    \end{align}
    so that $K_u(\lambda)=\log Z_u(\lambda)$. We then have
    \begin{align}
        K_u'(\lambda)
        &=
        \frac{Z_u'(\lambda)}{Z_u(\lambda)},\qquad
        K_u''(\lambda)
        =
        \frac{Z_u''(\lambda)}{Z_u(\lambda)}
        -
        \left(
            \frac{Z_u'(\lambda)}{Z_u(\lambda)}
        \right)^2.
    \end{align}
    Since $Z_u$ is finite on an open interval containing $[0,1]$, differentiation
    may be exchanged with expectation by dominated convergence, giving
    \begin{align}
        Z_u'(\lambda)
        &=
        \ev_{\mathbb P^u}\!\left[
            \ell_u e^{\lambda\ell_u}
        \right].
    \end{align}
    Similarly,
    \begin{align}
        Z_u''(\lambda)
        &=
        \ev_{\mathbb P^u}\!\left[
            \ell_u^2 e^{\lambda\ell_u}
        \right].
    \end{align}
    Substituting these expressions and using
    \begin{align}
        \frac{\d\mathbb P_\lambda^u}{\d\mathbb P^u}
        =
        \frac{e^{\lambda\ell_u}}{Z_u(\lambda)}
    \end{align}
    gives the desired relations
    \begin{align}
        K_u'(\lambda)
        &=
        \ev_{\mathbb P_\lambda^u}[\ell_u],\qquad
        K_u''(\lambda)
        =
        \operatorname{Var}_{\mathbb P_\lambda^u}(\ell_u).
    \end{align}\hfill\(\blacksquare\)

\subsection{Proof of Corollary~\ref{corr:profile_characterization}}\label{sec:profile_characterization_corr_proof}
        The first criterion follows immediately from the strict convexity of
        $K_u$ together with $K_u(0)=K_u(1)=0$. If
        $\mathbb P^u\neq\mathbb P^\star$, then
        \begin{align}
            K_u(\lambda)<0,
            \qquad
            \lambda\in(0,1),
        \end{align}
        whereas if $\mathbb P^u=\mathbb P^\star$, then $K_u\equiv0$.

        Likewise, strict convexity and the equal endpoint values imply
        \begin{align}
            K_u'(0)<0,
            \qquad
            K_u'(1)>0,
        \end{align}
        whenever $\mathbb P^u\neq\mathbb P^\star$. Hence
        $K_u'(\lambda)=0$ for some $\lambda\in\{0,1\}$ if and only if
        $\mathbb P^u=\mathbb P^\star$.

        Finally, using Proposition~\ref{prop:profile_characterization},
        \begin{align}
            K_u''(\lambda)
            =
            \operatorname{Var}_{\mathbb P_\lambda^u}(\ell_u).
        \end{align}
        Thus $K_u''(\lambda)=0$ if and only if $\ell_u$ is constant
        $\mathbb P_\lambda^u$-a.s. Since
        $\mathbb P_\lambda^u$ and $\mathbb P^u$ are equivalent, this is
        equivalent to $\ell_u$ being constant $\mathbb P^u$-a.s. Since
        \begin{align}
            e^{\ell_u}
            =
            \frac{\d\mathbb P^\star}{\d\mathbb P^u},
        \end{align}
        and both $\mathbb P^\star$ and $\mathbb P^u$ are probability
        measures, this is possible only if
        \begin{align}
            \frac{\d\mathbb P^\star}{\d\mathbb P^u}
            =
            1
            \qquad
            \mathbb P^u\text{-a.s.},
        \end{align}
        i.e., $\mathbb P^\star=\mathbb P^u$. The converse follows
        immediately from $\ell_u=0$ $\mathbb P^u$-a.s.\hfill\(\blacksquare\)
\subsection{Proof Sketch for KL Regression Interpretation}\label{sec:proof_regression_interpretation}

    Fix $y\in\mathsf Y$. Since $u^y,u^{\star,y}\in\mathcal U$, both $\mathbb P^{u,y}$ and $\mathbb P^{\star,y}$ are equivalent to $\mathbb P$. Their Radon--Nikodym derivatives with respect to $\mathbb P$ are
    \begin{align}
        \frac{\d\mathbb P^{u,y}}{\d\mathbb P}
        &=
        \exp\left(
            \int_0^T u^y(s,X_s)^\top\dd W_s
            -\frac12\int_0^T\|u^y(s,X_s)\|^2\dd s
        \right),\\
        \frac{\d\mathbb P^{\star,y}}{\d\mathbb P}
        &=
        \exp\left(
            \int_0^T u^{\star,y}(s,X_s)^\top\dd W_s
            -\frac12\int_0^T\|u^{\star,y}(s,X_s)\|^2\dd s
        \right).
    \end{align}
    Taking their ratio gives
    \begin{equation}\label{eqn:rn_ratio}
        \log\frac{\d\mathbb P^{\star,y}}{\d\mathbb P^{u,y}}
        =
        \int_0^T
        \left(u^{\star,y}-u^y\right)(s,X_s)^\top\dd W_s
        -\frac12\int_0^T
        \left(
            \|u^{\star,y}(s,X_s)\|^2-\|u^y(s,X_s)\|^2
        \right)\dd s.
    \end{equation}
    Under $\mathbb P^{u,y}$,
    \begin{align}
        W_t^{u,y}
        =
        W_t-\int_0^t u^y(s,X_s)\dd s
    \end{align}
    is a Brownian motion, so
    \begin{align}
        \dd W_t
        =
        \dd W_t^{u,y}
        +
        u^y(t,X_t)\dd t.
    \end{align}
    Substituting this into \eqref{eqn:rn_ratio} gives
    \begin{align}
        \log\frac{\d\mathbb P^{\star,y}}{\d\mathbb P^{u,y}}
        &=
        \int_0^T
        \left(u^{\star,y}-u^y\right)(s,X_s)^\top\dd W_s^{u,y}\\
        &\quad+
        \int_0^T
        \left(u^{\star,y}-u^y\right)(s,X_s)^\top u^y(s,X_s)\dd s\\
        &\quad-
        \frac12\int_0^T
        \left(
            \|u^{\star,y}(s,X_s)\|^2-\|u^y(s,X_s)\|^2
        \right)\dd s\\
        &=
        \int_0^T
        \left(u^{\star,y}-u^y\right)(s,X_s)^\top\dd W_s^{u,y}
        -
        \frac12\int_0^T
        \left\|u^{\star,y}-u^y\right\|^2(s,X_s)\dd s.
    \end{align}
    To justify taking expectations, suppose that
    $\operatorname{KL}(\mathbb P^{u,y}\|\mathbb P^{\star,y})<\infty$,
    as required by the finite-loss assumption. Write
    $\delta_t=(u^{\star,y}-u^y)(t,X_t)$ and stop at
    $\tau_n=T\wedge\inf\{t:\int_0^t\lVert\delta_s\rVert^2\dd s\geq n\}$.
    The stopped stochastic integral is square-integrable and has mean zero.
    Applying the density-ratio identity at $\tau_n$ and the data-processing
    inequality for relative entropy under restriction to $\mathcal F_{\tau_n}$ gives
    \[
        \frac12\ev_{\mathbb P^{u,y}}\!\left[
            \int_0^{\tau_n}\lVert\delta_s\rVert^2\dd s
        \right]
        \leq \operatorname{KL}(\mathbb P^{u,y}\|\mathbb P^{\star,y}).
    \]
    Monotone convergence therefore shows that the full stochastic integral
    is square-integrable and has mean zero. Taking expectations gives
    \begin{align}
        \operatorname{KL}(\mathbb P^{u,y}\|\mathbb P^{\star,y})
        =
        \frac12
        \ev_{\mathbb P^{u,y}}\left[
            \int_0^T
            \left\|u^y-u^{\star,y}\right\|^2(s,X_s)
            \dd s
        \right].
    \end{align}
    Reversing the roles of $\mathbb P^{u,y}$ and $\mathbb P^{\star,y}$,
    with the same localization argument and assuming the reverse KL divergence
    is finite, gives
    \begin{align}
        \operatorname{KL}(\mathbb P^{\star,y}\|\mathbb P^{u,y})
        =
        \frac12
        \ev_{\mathbb P^{\star,y}}\left[
            \int_0^T
            \left\|u^y-u^{\star,y}\right\|^2(s,X_s)
            \dd s
        \right].
    \end{align}\hfill\(\blacksquare\)

\subsection{Derivation of the Optimal Control for OU Processes}\label{sec:analytical_control_derivation}
    The Ornstein--Uhlenbeck SDE that we are interested in takes the form
    \begin{align}\label{eqn:ou_sde}
        \d X_t = A(\mu-X_t)\dd t + \sigma \dd W_t, \quad X_0 = x_0,\quad t\in[0,T],
    \end{align}
    with square matrix $A\in\mathbb R^{d\times d}$, vector $\mu\in\mathbb R^d$ and diffusion matrix $\sigma\in\mathbb R^{d\times d'}$. Gaussian observations are generated at times $0<t_1<\dots<t_N$ as
    \begin{align}
        Y_i = HX_{t_i} +\varepsilon_i,\quad \varepsilon_i \sim \mathcal N(0_m,R),
    \end{align}
    where $H\in \mathbb R^{m\times d}$ is the observation matrix and $R\in\mathbb R^{m\times m }$ is a symmetric positive definite covariance matrix describing observation noise. We assume that $\varepsilon_i$ are mutually independent and independent of the Brownian motion $W$.

    For a fixed observation sequence $y$, the optimal control at an arbitrary time $t\in[0,T]$ is given by Doob's $h$-transform as $u^{\star,y}(t,x) = \sigma^\top\nabla_x\log p(y_{\mathrm{future}}\mid X_t = x)$, where $y_{\mathrm{future}}$ is the subset of observations that are strictly in the future at time $t$. Since this quantity only depends on future observations and only depends on $x$ through its initial condition, we can without loss of generality focus on $\sigma^\top\nabla_{x_0}\log p(y_{1:N})$. Problems for other times are trivially mapped to problems of this type by shifting observation times and removing past observations.

    We have $Y_{1:N}\sim \mathcal N(\mu_Y,\Sigma_Y)$ for unknown $\mu_Y$ and $\Sigma_Y$ since everything is linear and Gaussian. We have
    \begin{align}
        \mu_Y & =\ev_{\mathbb P}[Y_{1:N}]= \ev_{\mathbb P}\begin{bmatrix}
        Y_1\\
        \vdots\\
        Y_N
    \end{bmatrix} = \ev_{\mathbb P}\begin{bmatrix}
        HX_{t_1} + \varepsilon_1\\
        \vdots\\
        HX_{t_N} + \varepsilon_N
    \end{bmatrix} = \begin{bmatrix}
        H\mu_{1}\\
        \vdots\\
        H\mu_{N}
    \end{bmatrix}
    \end{align}
    where $\mu_i = \ev_{\mathbb P}[X_{t_i}]$. Similarly, the elements of the covariance matrix $\Sigma_Y$ are computed as
    \begin{align}
        \operatorname{Cov}(Y_i,Y_j) &= \operatorname{Cov}(HX_{t_i} + \varepsilon_i, HX_{t_j} + \varepsilon_j)\\
        &= \operatorname{Cov}(HX_{t_i},HX_{t_j}) + \operatorname{Cov}(\varepsilon_i,\varepsilon_j)\\
        &= H\operatorname{Cov}(X_{t_i},X_{t_j})H^\top + \delta_{ij}R.
    \end{align}
    We next compute the mean and covariances of the latent diffusion $X$. The Ornstein--Uhlenbeck SDE in~\eqref{eqn:ou_sde} can be solved as follows:
    \begin{equation}
    \begin{aligned}
        \d X_t &= A(\mu-X_t)\dd t + \sigma \dd W_t\\
        \mathrm{e}^{At}\d X_t &= \mathrm{e}^{At}A(\mu-X_t)\dd t + \mathrm{e}^{At}\sigma \dd W_t\\
        \mathrm{e}^{At}(\d X_t + AX_t\dd t) &= \mathrm{e}^{At}A\mu\dd t + \mathrm{e}^{At}\sigma \dd W_t\\
        \d(\mathrm{e}^{At}X_t) &= \mathrm{e}^{At}A\mu\dd t +\mathrm{e}^{At}\sigma \dd W_t\\
        \mathrm{e}^{At}X_t - X_0 &= \int_0^t\mathrm{e}^{As}A\mu\dd s + \int_0^t\mathrm{e}^{As}\sigma \dd W_s\\
        X_t - \mathrm{e}^{-At}X_0 &= \mathrm{e}^{-At}\int_0^t\mathrm{e}^{As}A\mu\dd s + \mathrm{e}^{-At}\int_0^t\mathrm{e}^{As}\sigma \dd W_s\\
        X_t - \mathrm{e}^{-At}X_0 &= (\mathrm{I}_d - \mathrm{e}^{-At})\mu + \mathrm{e}^{-At}\int_0^t\mathrm{e}^{As}\sigma \dd W_s,
    \end{aligned}
    \end{equation}
    which, using the initial condition $X_0 = x_0$, gives the strong solution
    \begin{align}
        X_t = \mu + \e^{-At}(x_0 - \mu) + \int_0^t\e^{A(s-t)}\sigma \dd W_s.
    \end{align}
    By the zero-mean property of the It\^o integral, this immediately yields
    \begin{align}
        \mu_{i} = \mu + \e^{-At_i}(x_0 - \mu).
    \end{align}
    The covariance between different times can be computed as
    \begin{equation}
    \begin{aligned}
        \operatorname{Cov}(X_s,X_t) &= \ev_{\mathbb P}\left[(X_s - \ev_{\mathbb P}[X_s])(X_t - \ev_{\mathbb P}[X_t])^\top\right]\\
        &= \ev_{\mathbb P}\left[\left(\int_0^s\e^{A(r-s)}\sigma\dd W_r\right)\left(\int_0^t\e^{A(r-t)}\sigma\dd W_r\right)^\top\right]\\
        &= \ev_{\mathbb P}\left[\left(\int_0^{\min(s,t)}\e^{A(r-s)}\sigma\dd W_r\right)\left(\int_0^{\min(s,t)}\e^{A(r-t)}\sigma\dd W_r\right)^\top\right]\\
        &= \int_0^{\min(s,t)}\e^{A(r-s)}\sigma\sigma^\top\e^{A^\top (r-t)}\dd r\\
        &= \e^{-As}\underbrace{\left(\int_0^{\min(s,t)}\e^{Ar}\sigma\sigma^\top\e^{A^\top r}\dd r\right)}_{(\star)}\e^{-A^\top t},
    \end{aligned}
    \end{equation}
    using the It\^o isometry. The integral $(\star)$ can be computed efficiently using matrix exponentials, see~\citet{LoanVan}. With this we have all the pieces that we need. We get the final expression
    \begin{align}
        \sigma^\top\nabla_{x_0}\log p(y_{1:N}) &= \sigma^\top\nabla_{x_0}\left(-\frac{1}{2}(y_{1:N} - \mu_Y)^\top\Sigma_{Y}^{-1}(y_{1:N} - \mu_Y)\right)\\
        &= \sigma^\top(\nabla_{x_0}\mu_Y^\top)\Sigma_{Y}^{-1}(y_{1:N} - \mu_Y)\\
        &= \sigma^\top\nabla_{x_0}\left(\begin{bmatrix}
            H(\mu+\e^{-At_1}(x_0-\mu))\\
            \vdots\\
            H(\mu+\e^{-At_N}(x_0-\mu))
        \end{bmatrix}^{\top}\right)\Sigma_{Y}^{-1}(y_{1:N} - \mu_Y)\\
        &= \sigma^\top\left(\begin{bmatrix}
            H\e^{-At_1}\\
            \vdots\\
            H\e^{-At_N}
        \end{bmatrix}^{\top}\right)\Sigma_{Y}^{-1}(y_{1:N} - \mu_Y).
    \end{align}

\subsection{Proof of Proposition~\ref{prop:opt_twisting}}\label{sec:proof_optimal_twisting}
        Define, for \(i=1,\dots,N-1\),
        \begin{align}
            \varphi_i^y(x_i^+)
            &:=
            \ev_{\mathbb P}\left[
                \prod_{j=i+1}^N g_j(y_j\mid X_{t_j})
                \,\middle|\, X_{t_i}=x_i^+
            \right]
            =
            h_{i+1}^y(t_i,x_i^+),
        \end{align}
        and \(\varphi_0^y=\varphi_N^y:=1\).
        Bayes' formula gives
        \begin{align}\label{eqn:optimal_twisting_proposal}
            \mathbb M_i^y(\d x_i\mid x_{i-1}^+)
            &:=
            \mathbb P_i(\d x_i\mid x_{i-1}^+,Y_{i:N}=y_{i:N})\\
            &=
            \frac{
                g_i(y_i\mid x_i^+)\varphi_i^y(x_i^+)
            }{
                h_i^y(t_{i-1},x_{i-1}^+)
            }
            \mathbb P_i(\d x_i\mid x_{i-1}^+).
        \end{align}
        The denominator is the normalizing constant:
        \begin{align}\label{eqn:optimal_twisting_local_normalizer}
            \ev_{\mathbb P_i(\cdot\mid x_{i-1}^+)}
            \left[
                g_i(y_i\mid X_{t_i})\varphi_i^y(X_{t_i})
            \right]=
            h_i^y(t_{i-1},x_{i-1}^+).
        \end{align}
        Hence, on the support of \(\mathbb M_i^y(\cdot\mid x_{i-1}^+)\),
        \begin{align}
            \frac{
                \d \mathbb P_i(\cdot\mid x_{i-1}^+)
            }{
                \d \mathbb M_i^y(\cdot\mid x_{i-1}^+)
            }(x_i)
            =
            \frac{
                h_i^y(t_{i-1},x_{i-1}^+)
            }{
                g_i(y_i\mid x_i^+)\varphi_i^y(x_i^+)
            }.
        \end{align}
        Substituting this into the definition of \(G_i^y\)
        in~\eqref{eqn:twisted_weight} yields
        \begin{align}
            G_i^y(x_i,x_{i-1}^+)
            &=
            g_i(y_i\mid x_i^+)
            \frac{
                h_i^y(t_{i-1},x_{i-1}^+)
            }{
                g_i(y_i\mid x_i^+)\varphi_i^y(x_i^+)
            }
            \frac{
                \varphi_i^y(x_i^+)
            }{
                \varphi_{i-1}^y(x_{i-1}^+)
            }\\
            &=
            \frac{
                h_i^y(t_{i-1},x_{i-1}^+)
            }{
                \varphi_{i-1}^y(x_{i-1}^+)
            }.
        \end{align}
        For \(i\ge2\), the definition of the twisting potential gives
        \[
            \varphi_{i-1}^y(x_{i-1}^+)
            =
            h_i^y(t_{i-1},x_{i-1}^+),
        \]
        and therefore \(G_i^y=1\). For \(i=1\), we get
        \begin{align}
            G_1^y
            =
            \frac{h_1^y(0,x_0)}{\varphi_0^y(x_0)}
            =
            L(y),
        \end{align}
        since \(x_0\) is fixed and \(\varphi_0^y\equiv1\). For all \(i\), the
        optimal weight functions are thus state-independent. Finally,
        for $i=1,\dots,N-1$,
        \(\varphi_i^y(x_i^+)=h_{i+1}^y(t_i,x_i^+)=\exp(-V_{i+1}^{\star,y}(x_i^+))\)
        follows from~\eqref{eqn:h_local_ev}.\hfill\(\blacksquare\)

\section{Network Architecture and Hyperparameters}\label{sec:network_architecure}
    We parameterize the functions $u_i^\theta$ and $V_i^\theta$ as fully connected neural networks with two hidden layers of width $64d$. Both hidden layers use the leaky ReLU activation with a negative slope of $0.01$. No output activation is used. State and observation inputs are standardized before the first layer as $(x-\mu_x)/s_x$ and $(y-\mu_y)/s_y$, respectively, using the model-specific constants in Table~\ref{tab:standardization}.
        \begin{table}[H]
        \centering
        \begin{tabular}{lcccc}
            \toprule
            Model
                & $\mu_x$
                & $s_x$
                & $\mu_y$
                & $s_y$ \\
            \midrule
            Spring-mass
                & $0$
                & $1$
                & $0$
                & $1$ \\
            Spring-mass (twisting experiment)
                & $0$
                & $2$
                & $0$
                & $2$ \\
            Lorenz--63
                & $0$
                & $20$
                & $0$
                & $20$ \\
            Lorenz--96
                & $0$
                & $3$
                & $0$
                & $3$ \\
            Von Mises experiment
                & $0$
                & $1$
                & $0$
                & $1$ \\
            \bottomrule
        \end{tabular}
        \caption{Model-specific constants used to standardize state and observation inputs. States and observations are transformed componentwise as $(x-\mu_x)/s_x$ and $(y-\mu_y)/s_y$, respectively.}
        \label{tab:standardization}
    \end{table}

    We use the Adam optimizer with slight $L^2$ regularization ($\mathtt{weight\_decay}=10^{-6}$). We use the \texttt{ReduceLROnPlateau} learning rate scheduler with an initial learning rate of $0.01$ (except for the $8$-dimensional Lorenz model with $10$ observations, which uses $0.001$), a patience setting of $1000$, and a reduction factor of $0.5$. The scheduler monitors the unsmoothed training loss. After each learning rate reduction, we reset the best-loss reference and patience counter, so that subsequent plateau detection is based on losses observed at the new learning rate. The batch size is $10{,}000$, consisting of 100 observation sequences and 100 realizations for each observation sequence ($M=B=100$). The number of optimization steps (epochs) is shown together with the training curves in Appendix~\ref{sec:loss_curves}. For further implementation details we refer to the code which has been made available\footnote{Code available at: \url{https://github.com/KarlHammar/LowVarianceISforSDE}.}.
    
\section{Recursive Bias Ablation}\label{sec:B_ablation}
    
    We vary $B$ from 1 to 100 in~\eqref{eqn:potential_loss_function} in the spring-mass system in $d = 10$ (the same system studied in Section~\ref{sec:recursive_vs_full_results}). The controller loss uses 100 samples throughout and only the number of samples in the potential target varies. The results are shown in Table~\ref{tab:B_ablation}. The dependence on $B$ stabilizes quickly, indicating that $100$ (which is used) is sufficiently large to avoid bias in the target for the potential loss being the limiting factor.
    \begin{table}[H]
        \centering
        \begin{tabular}{c cc}
        \toprule
        Controller / $K$ & RESS & RESS std. \\
        \midrule
        Bootstrap & 0.0025 & 0.0018 \\
        $K=1$ & 0.7879 & 0.0284 \\
        $K=2$ & 0.7882 & 0.0277 \\
        $K=5$ & 0.7896 & 0.0271 \\
        $K=10$ & 0.7838 & 0.0277 \\
        $K=20$ & 0.7916 & 0.0265 \\
        $K=50$ & 0.7934 & 0.0263 \\
        $K=100$ & 0.7934 & 0.0282 \\
        \midrule
        Analytic & 0.8443 & 0.0067 \\
        \bottomrule
        \end{tabular}
        \caption{Sensitivity of recursive training to the number of samples $B$ used in the recursion. The ESS is stable across the tested values of $B$, suggesting that the recursion is not noticeably affected by finite-$B$ bias over this range. Standard deviations are taken over 100 observations and 1000 realizations are used for each observation.}\label{tab:B_ablation}
    \end{table}

\section{Training Behavior}\label{sec:loss_curves}
\begin{figure}[H]
    \centering
    \includegraphics[width=\linewidth]{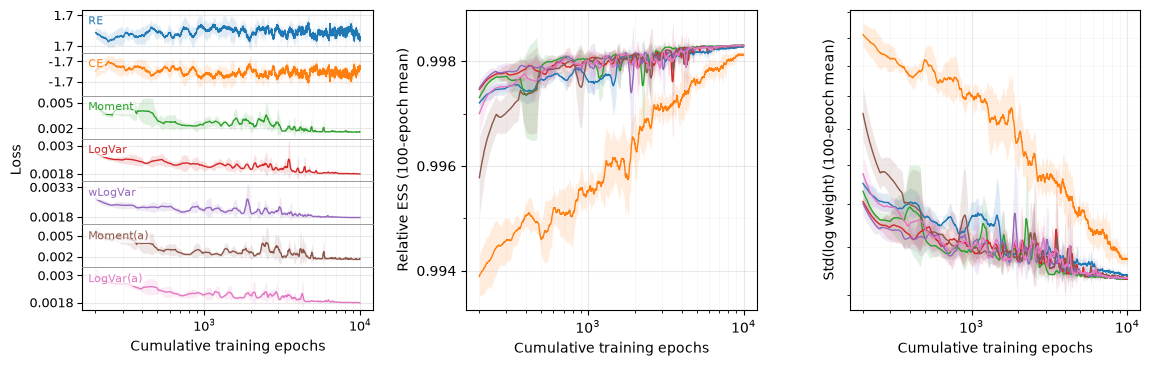}
    \caption{Training traces for the 2D spring model ($10^4$ epochs).}
    \label{fig:train_traces_1}
\end{figure}

\begin{figure}[H]
    \centering
    \includegraphics[width=\linewidth]{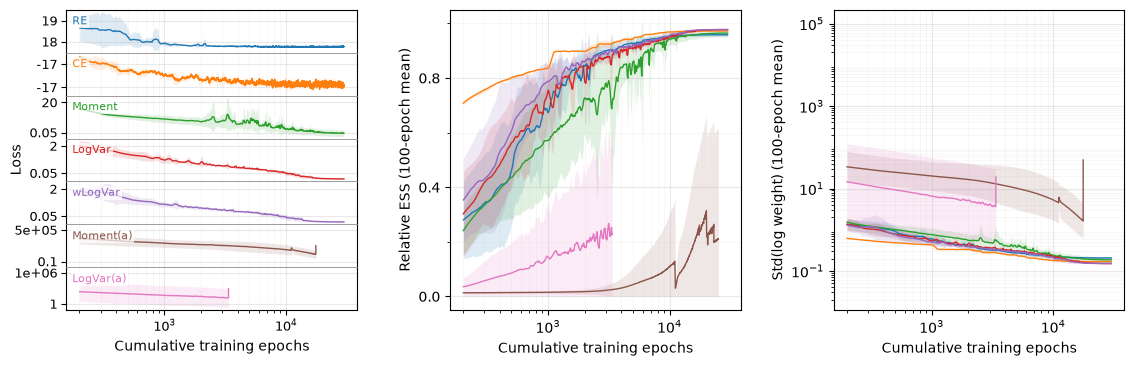}
    \caption{Training traces for the 20D spring model ($3\cdot10^4$ epochs). The $\momenta$ and $\logvara$ traces stop early due to divergence.}
    \label{fig:train_traces_2}
\end{figure}

\begin{figure}[H]
    \centering
    \includegraphics[width=\linewidth]{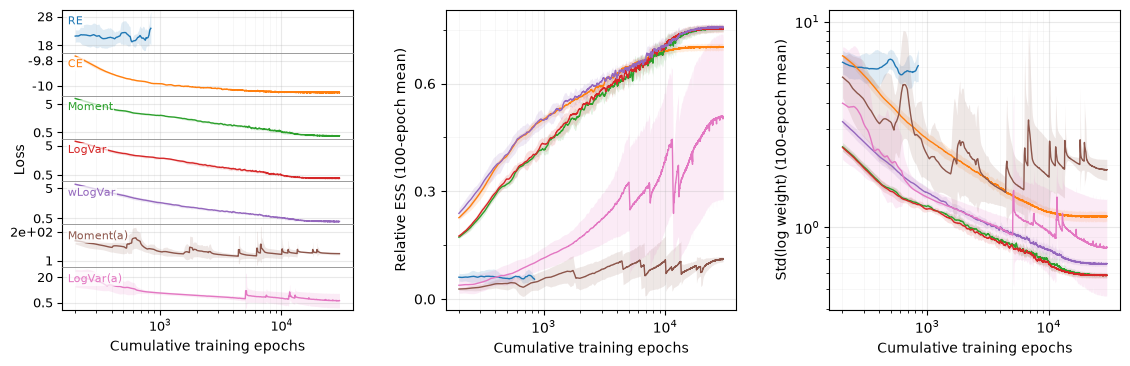}
    \caption{Training traces for the Lorenz 63 model with $\sigma_y = 5$ ($3\cdot10^4$ epochs). The $\re$ traces stop early due to divergence.}
    \label{fig:train_traces_3}
\end{figure}

\begin{figure}[H]
    \centering
    \includegraphics[width=\linewidth]{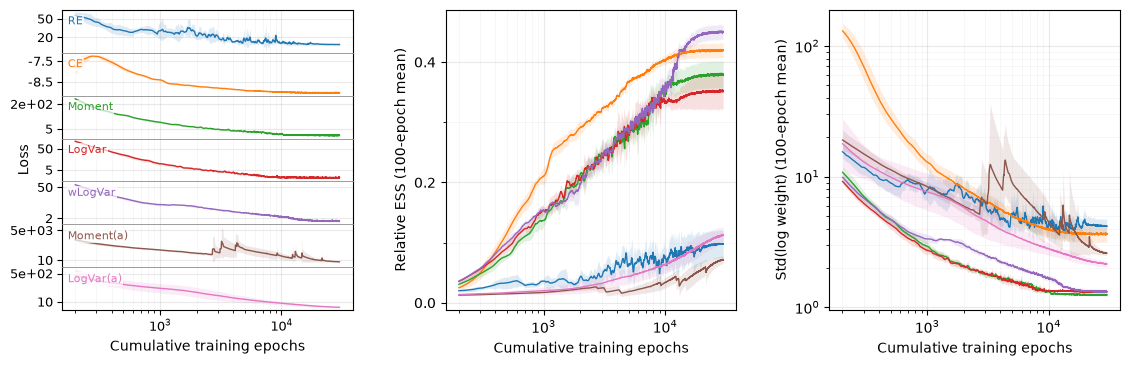}
    \caption{Training traces for the Lorenz 63 model with $\sigma_y = 1$ ($3\cdot10^4$ epochs).}
    \label{fig:train_traces_4}
\end{figure}

\begin{figure}[H]
    \centering
    \includegraphics[width=\linewidth]{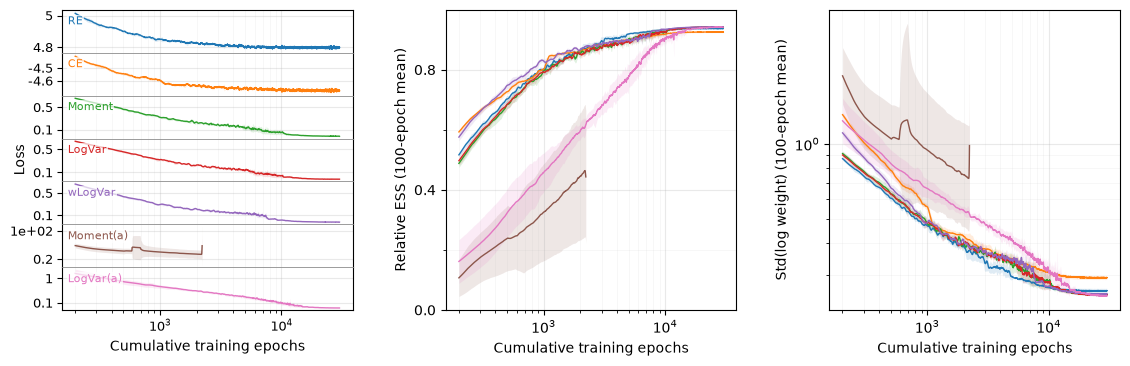}
    \caption{Training traces for the 8D Lorenz 96 model ($3\cdot10^4$ epochs). The $\momenta$ traces stop early due to divergence.}
    \label{fig:train_traces_5}
\end{figure}

\begin{figure}[H]
    \centering
    \includegraphics[width=\linewidth]{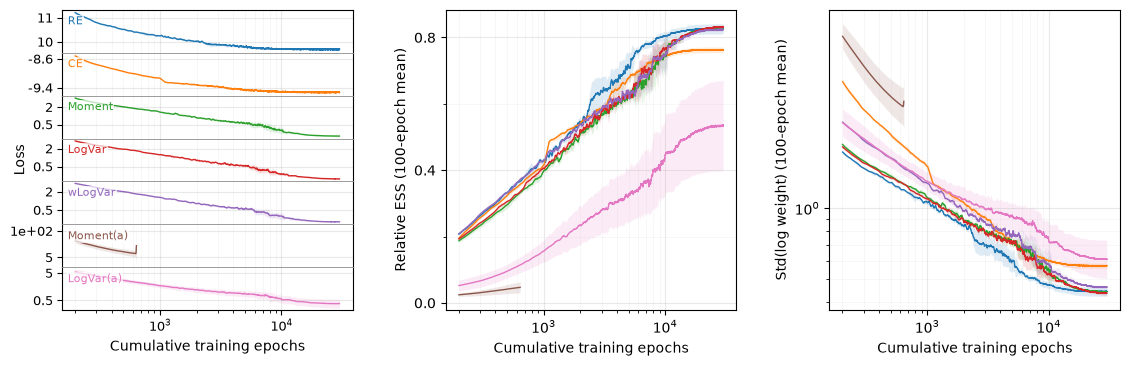}
    \caption{Training traces for the 16D Lorenz 96 model ($3\cdot10^4$ epochs). The $\momenta$ traces stop early due to divergence.}
    \label{fig:train_traces_6}
\end{figure}

\begin{figure}[H]
    \centering
    \includegraphics[width=\linewidth]{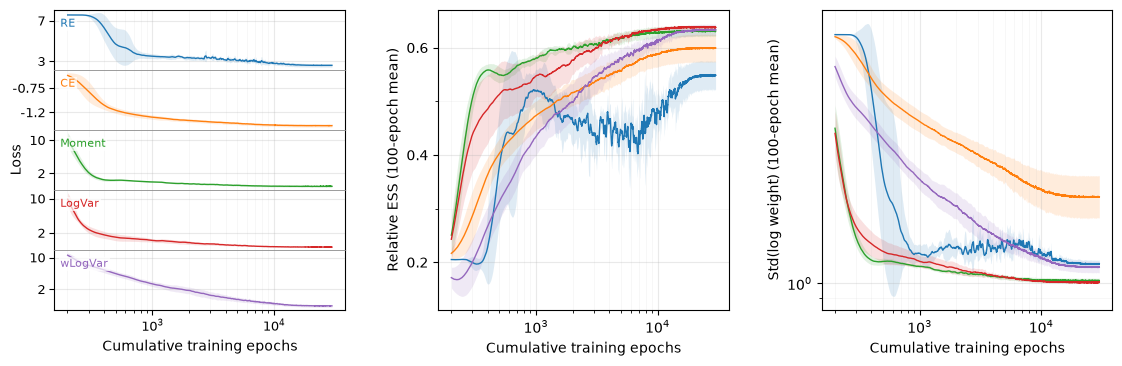}
    \caption{Training traces for the von Mises experiment ($3\cdot10^4$ epochs).}
    \label{fig:train_traces_7}
\end{figure}

    Figures~\ref{fig:train_traces_1}--\ref{fig:train_traces_7} show training diagnostics for the single-observation benchmarks. From left to right, the panels show loss, RESS, and the standard deviation of the single-sample estimator $\widehat\ell_1(y)$ against cumulative training epochs. The curves are smoothed over 100 epochs, and faint bands indicate $\pm$ one empirical standard deviation across training seeds.

\vspace{-0.5cm}
\vspace{-0.5cm}

\vspace{-0.5cm}
\vspace{-0.5cm}

\begin{figure}[H]
    \centering
    \includegraphics[width=\linewidth]{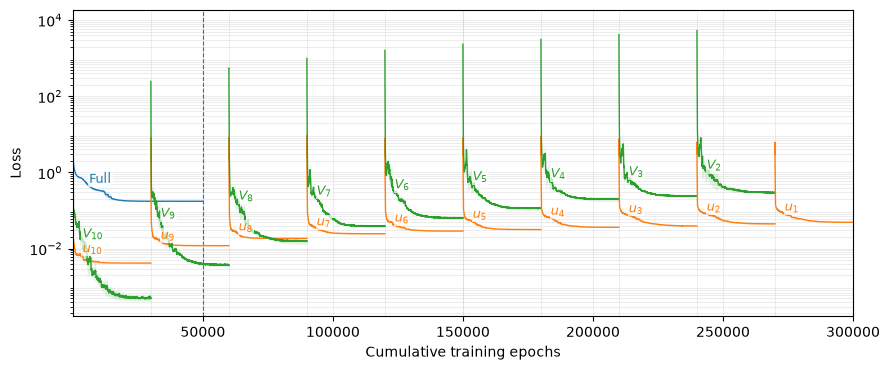}
    \caption{Full and recursive training in the spring-mass system: $5\cdot10^4$ epochs for full training and $3\cdot10^4$ epochs per recursive stage ($3\cdot10^5$ total).}
    \label{fig:2_train_traces_spring}
\end{figure}

\begin{figure}[H]
    \centering
    \includegraphics[width=\linewidth]{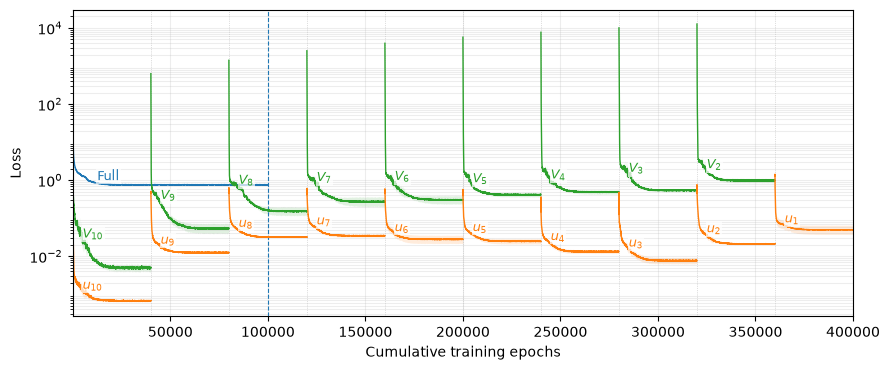}
    \caption{Full and recursive training in the Lorenz 63 system: $10^5$ epochs for full training and $4\cdot10^4$ epochs per recursive stage ($4\cdot10^5$ total).}
    \label{fig:2_train_traces_lorenz_63}
\end{figure}

\begin{figure}[H]
    \centering
    \includegraphics[width=\linewidth]{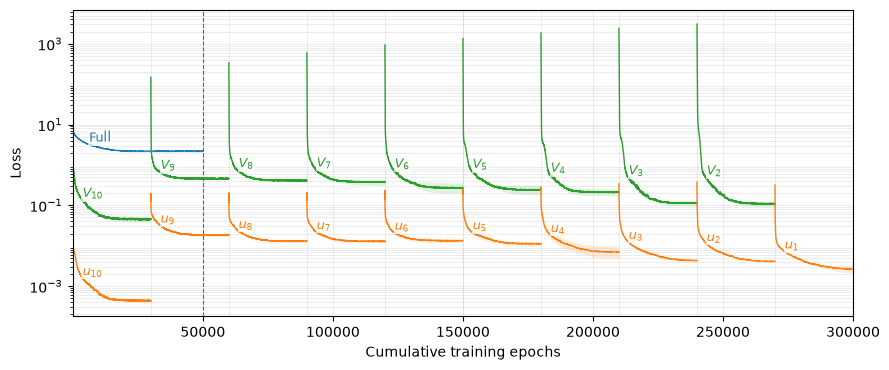}
    \caption{Full and recursive training in the Lorenz 96 system: $5\cdot10^4$ epochs for full training and $3\cdot10^4$ epochs per recursive stage ($3\cdot10^5$ total).}
    \label{fig:2_train_traces_lorenz_96}
\end{figure}

    Figures~\ref{fig:2_train_traces_spring}--\ref{fig:2_train_traces_lorenz_96} contain loss traces from the comparison of full and recursive training. The blue curve shows the full controller, while the orange and green curves show the sequentially trained interval controllers and value networks. Curves are smoothed over 100 epochs, and faint bands of matching colors indicate $\pm$ one empirical standard deviation across training seeds. Full training uses fewer but more expensive optimizer updates.


\begin{figure}[H]
    \centering
    \includegraphics[width=\linewidth]{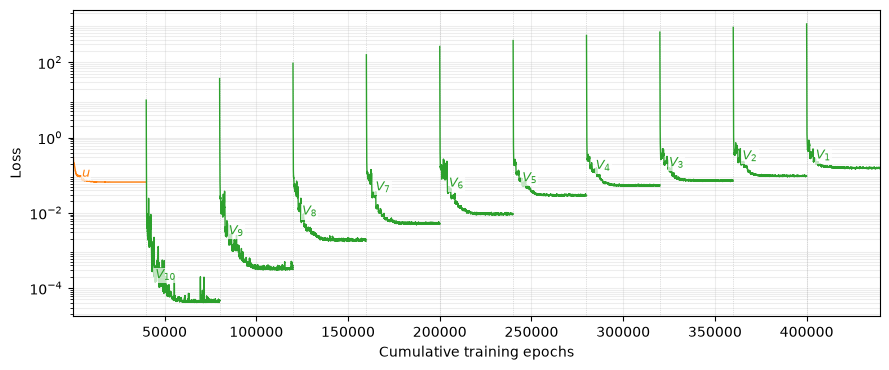}
    \caption{Training traces for the twisting experiment ($4\cdot10^4$ epochs per stage; $4.4\cdot10^5$ total).}
    \label{fig:twisting_train_traces}
\end{figure}

    Figure~\ref{fig:twisting_train_traces} shows training for the twisting experiment. The orange curve is for the controller using up to 10 future observations, and the green curves are for value networks trained sequentially. Curves are smoothed over 100 epochs. In this experiment, a single training seed was used.

\bibliography{references}
\end{document}